%% file: main.tex
\documentclass[11pt,table]{article}
\usepackage{bold-preprint}
\usepackage{needspace}
\usepackage{titletoc}
\titlecontents{appsection}[1.6em]{}{\contentslabel{1.6em}}{}{\hfill\contentspage}
\titlecontents{appsubsection}[4em]{}{\contentslabel{2.4em}}{}{\hfill\contentspage}

\newsavebox{\stdtab}

\input{helpers}

\title{\mytitle}
\input{authors}
\input{sections/00_abstract}

\begin{document}
\maketitle

\begin{center}
  \begin{minipage}{\linewidth}
    \centering
    \includegraphics[width=\linewidth]{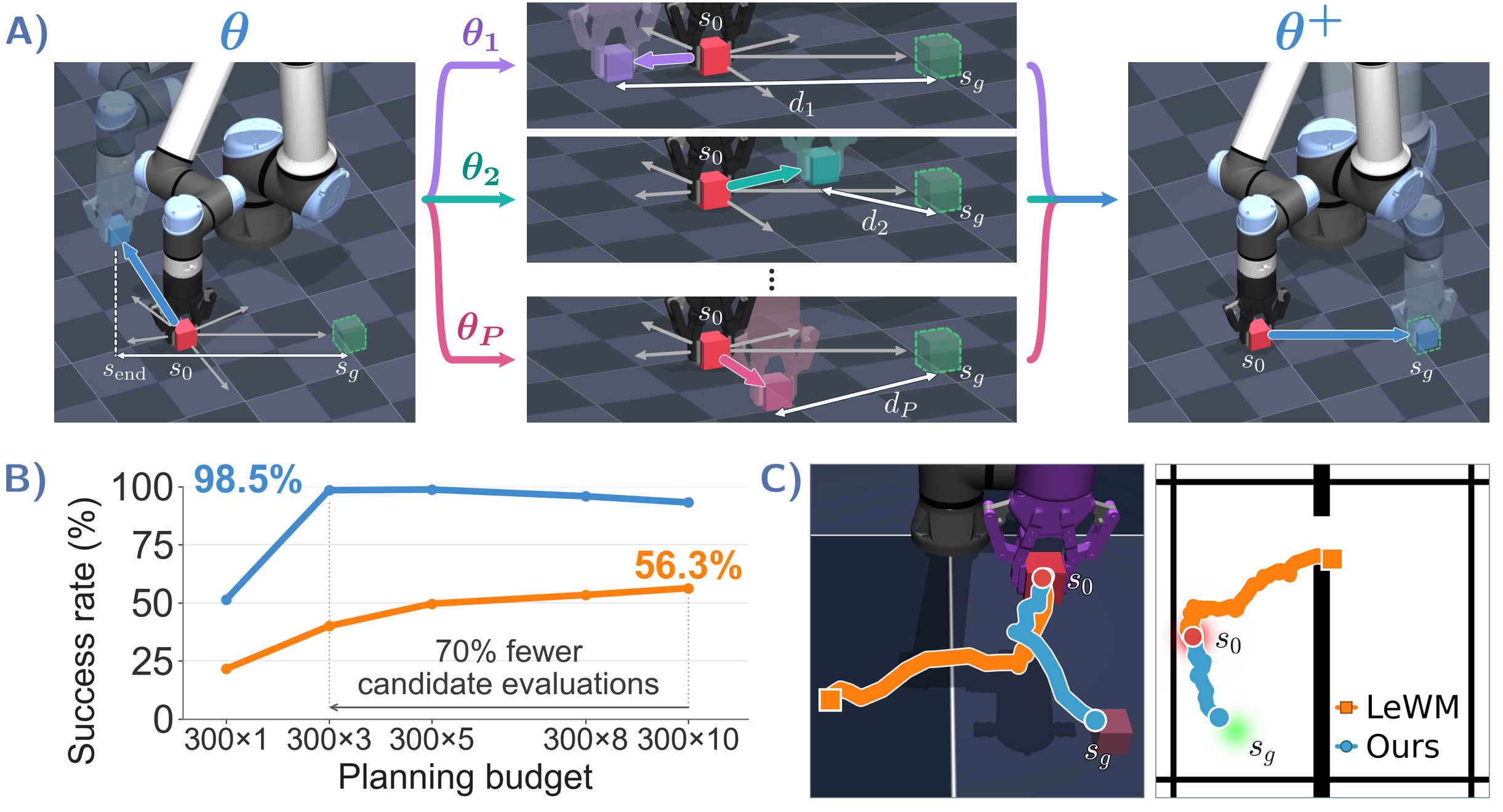}
    \captionsetup{hypcap=false}
    \captionof{figure}{\textbf{Post-training WMs for control}. (A) We post-train world models on non-differentiable downstream performance using zeroth-order methods. %
    (B) This allows to improve the WM for better control with less search without relying on an external policy module, and (C) enables planning on challenging tasks.}
    \label{fig:fig1}
  \end{minipage}
\end{center}

\input{sections/01_introduction}
\input{sections/02_related}
\input{sections/03_method}
\input{sections/04_results}
\input{sections/05_conclusions}

\bibliography{evolving-wm}
\bibliographystyle{plainnat}

\clearpage
\pdfbookmark[0]{Appendix}{appendix-contents}
\beginappendix
\startcontents[appendix]
\begingroup
  \setlength{\parskip}{0pt}
  \medskip
  {\bfseries\color{boldlink}Contents\par}
  \smallskip
  \printcontents[appendix]{app}{1}{\setcounter{tocdepth}{2}}
\endgroup
\input{sections/06_appendix}

\end{document}

%% file: helpers.tex
\newcommand{\mytitle}{
Post-training World Models for Control
}

\newcommand{\encparams}{\theta}
\newcommand{\predparams}{\theta}
\newcommand{\enc}{\text{enc}_{\encparams}}
\newcommand{\pred}{\text{pred}_{\predparams}}

\newcommand{\envname}[1]{\texttt{#1}}
\newcommand{\swm}{\texttt{swm}}

\newcommand{\sigreg}{\text{SIGReg}}

\newcommand{\policy}{\pi_{\textcolor{red}{\phi}}}
\newcommand{\wm}[1][]{\mathcal{M}_{\textcolor{oursblue}{\theta_{#1}}}}

\newcommand{\params}[2]{\theta_{#1}^{(#2)}}

\definecolor{oursblue}{RGB}{65,139,206}
\newcommand{\cmark}{\ding{51}}
\newcommand{\xmark}{\ding{55}}
\newcolumntype{C}{>{\centering\arraybackslash}X}

\newcommand{\Ours}{\textcolor{oursblue}{\textbf{Ours}}}

%% file: authors.tex
\author[*1,2]{Francesco Capuano}
\author[*1]{Tanish Baranwal}
\author[1]{James Harvey}
\author[1]{Alex Goldie}
\author[1]{Uljad Berdica}
\author[3]{Lucas Maes}
\author[1]{Bidipta Sarkar}
\author[1]{Mattie Fellows}
\author[2]{Ingmar Posner}
\author[1]{João F. Henriques}
\author[1]{Jakob N. Foerster}

\affiliation[1]{BOLD, University of Oxford}
\affiliation[2]{A2I, University of Oxford}
\affiliation[3]{Mila \& Université de Montréal}
\contribution[*]{Equal contribution.\quad Correspondence to: \href{mailto:capuano@robots.ox.ac.uk}{capuano@robots.ox.ac.uk}}

%% file: sections/00_abstract.tex
\abstract{%
The premise of Joint Embedding Predictive Architecture World Models (JEPA WMs) is to enable planning by predicting dynamics in latent space.
Yet JEPA WMs are never trained for planning itself, so prior works focusing on downstream performance rely on hand-engineered modifications deemed useful for control, such as using expert demonstrations, auxiliary loss terms, or more sophisticated planners.
In contrast, we present a recipe to directly train WMs for planning: first, learn environmental dynamics from offline data via a standard JEPA objective; then, post-train for downstream performance using zeroth-order optimization.
On new, challenging control tasks, post-training raises the average success rate across four simulated environments from 67\% to 88\% under the reference planning budget, and from 28\% to 55\% under \(30\times\) more restricted planning.
In both settings, post-trained WMs outperform many methods that rely on hand-engineered heuristics: a Bitter Lesson for training world models for control.

}

%% file: sections/01_introduction.tex
\begin{figure}
    \centering
    \includegraphics[width=\linewidth]{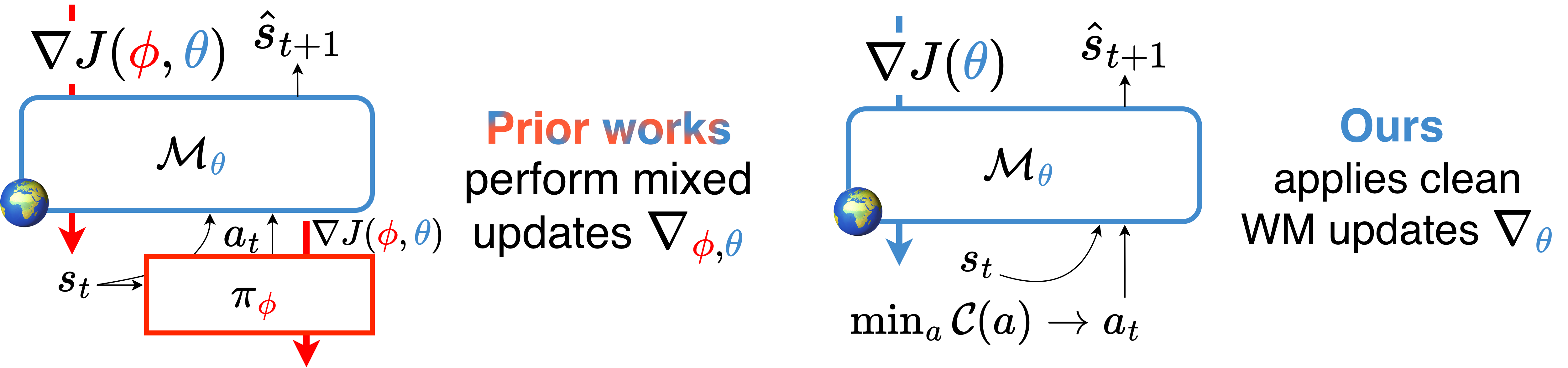}
    \caption{\textbf{We post-train world models without using a policy module.}
\emph{Left:} prior works train a separate policy module \( \policy \) to act within the world model \( \wm \), so updates mix policy and model parameters (\(\nabla_{\textcolor{red}{\phi},\textcolor{oursblue}{\theta}}\)).
\emph{Right:} we keep a fixed, non-parametric planner as actor, selecting actions by minimizing a cost functional \( \mathcal{C}(\mathbf{a}) \), and thus only apply clean WM updates \( \nabla_{\textcolor{oursblue}{\theta}} \).}
    \label{fig:ours-vs-theirs}
\end{figure}

\section{Introduction}

Planning within a dynamics model enables goal-oriented behaviors via trajectory optimization.
However, planning can be difficult to adopt since it relies on an accurate model of the environment's dynamics, which is rarely available in practice.
World models (WMs) can be used to learn these dynamics from task-agnostic data, opening a path to decision-making through planning~\citep{suttonDynaIntegratedArchitecture1991, hafner2019planet, lecun2022path}.
WMs trained on image data have typically combined dynamics prediction losses with pixel reconstruction~\citep{ha2018world, hafner2020dreamer, hafner2023dreamerv3}.
However, models trained with reconstruction have been shown to result in latent features that are uninformative for perception~\citep{balestrieroLearningReconstructionProduces2024}.
This motivates using Joint-Embedding Predictive Architectures (JEPAs)~\citep{lecun2022path}, which learn purely in latent space and avoid reconstruction altogether~\citep{assran2023self, bardes2024revisiting, assran2025v, balestriero2025lejepa}.

JEPA World Models (JEPA WMs)~\citep{zhouDINOWMWorldModels2025, maes2026leworldmodel} build on JEPA, and enable planning by predicting dynamics in latent space.
Nonetheless, JEPA WMs are never trained for planning, only for latent dynamics prediction under collapse-prevention regularization~\citep{balestriero2025lejepa, maes2026leworldmodel}; planning performance is only considered at test time as an evaluation metric.
Because downstream planning performance is non-differentiable, prior works seeking to improve JEPA's recipe for control rely on heuristics deemed useful for control, such as (1) using expert demonstration data (2) auxiliary loss terms or (3) more sophisticated planners.
In contrast, we show that gradient-free optimization enables incorporating downstream control performance into JEPA WMs without these heuristics.
Zeroth-order methods---such as Evolutionary Strategies~\citep{wierstra2014natural, salimans2017evolution, mania2018simple,sarkar2025evolution}---natively accommodate non-differentiable objectives, such as downstream planning performance.

Taken together, JEPA pre-training and gradient-free post-training constitute a simple recipe for training JEPA WMs for control.
First, learn a compact latent dynamics model with a JEPA objective entirely from non-expert, reward-free data~\citep{sobalLearningRewardFreeOffline2025, maes2026leworldmodel}.
Then, post-train the pre-trained WM directly on non-differentiable planning performance using zeroth-order optimization.
Our recipe mirrors those used to train language models~\citep{jaech2024openai}, which do acquire general priors through pre-training, and are then post-trained to perform downstream tasks without relying on external, task-specific policy modules.

Across four simulated environments, post-training raises the average success rate of pre-trained WMs from 67\% to 88\% under a standard planning budget, and 28\% to 55\% under a 30x smaller one.
In summary, our contributions are as follows:
\begin{itemize}
    \item \textbf{We develop a general recipe to post-train JEPA WMs for control.} %
    Our method post-trains off-the-shelf WMs pre-trained on dynamics modeling directly on non-differentiable planning performance.
    \item \textbf{We post-train WMs without relying on an external policy module.} %
    Rather than training a policy we improve the WM itself while a fixed planner acts within it, so any gain in planning performance is directly attributable to the WM alone.
    \item \textbf{We post-train WMs for more efficient planning.} %
    Post-trained WMs can be used for planning under much more stringent budgets, outperforming pre-trained models at a fraction of the search cost.
\end{itemize}

%% file: sections/02_related.tex
\section{Related works}
\label{sec:related}

\paragraph{JEPA WMs}
World Models (WMs) have been proposed as scalable, learned simulators~\citep{bruceGenieGenerativeInteractive2024a}, or as feature extractors for behavioral cloning via World Action Models (WAMs)~\citep{yeWorldActionModels2026}.
WMs can also be used for reasoning over imagined futures~\citep{suttonDynaIntegratedArchitecture1991, lecun2022path}, once they learn the dynamics of the environment.
LeWorldModel (LeWM)~\citep{maes2026leworldmodel} learns end-to-end a JEPA World Model from offline, reward-free data.
Its objective pairs next-latent prediction with an analytical anti-collapse regularizer (\sigreg~\citep{balestriero2025lejepa}), balanced by a single hyperparameter \( \lambda \):
\begin{equation}\label{eq:lejepa}
    \mathcal L_{\text{LeJEPA}} = \mathcal L_{\text{MSE}}(\hat z_{t+1}, z_{t+1}) + \lambda\, \mathcal L_{\text{\sigreg}}.
\end{equation}

\begin{figure}
    \centering
    \includegraphics[width=0.8\linewidth]{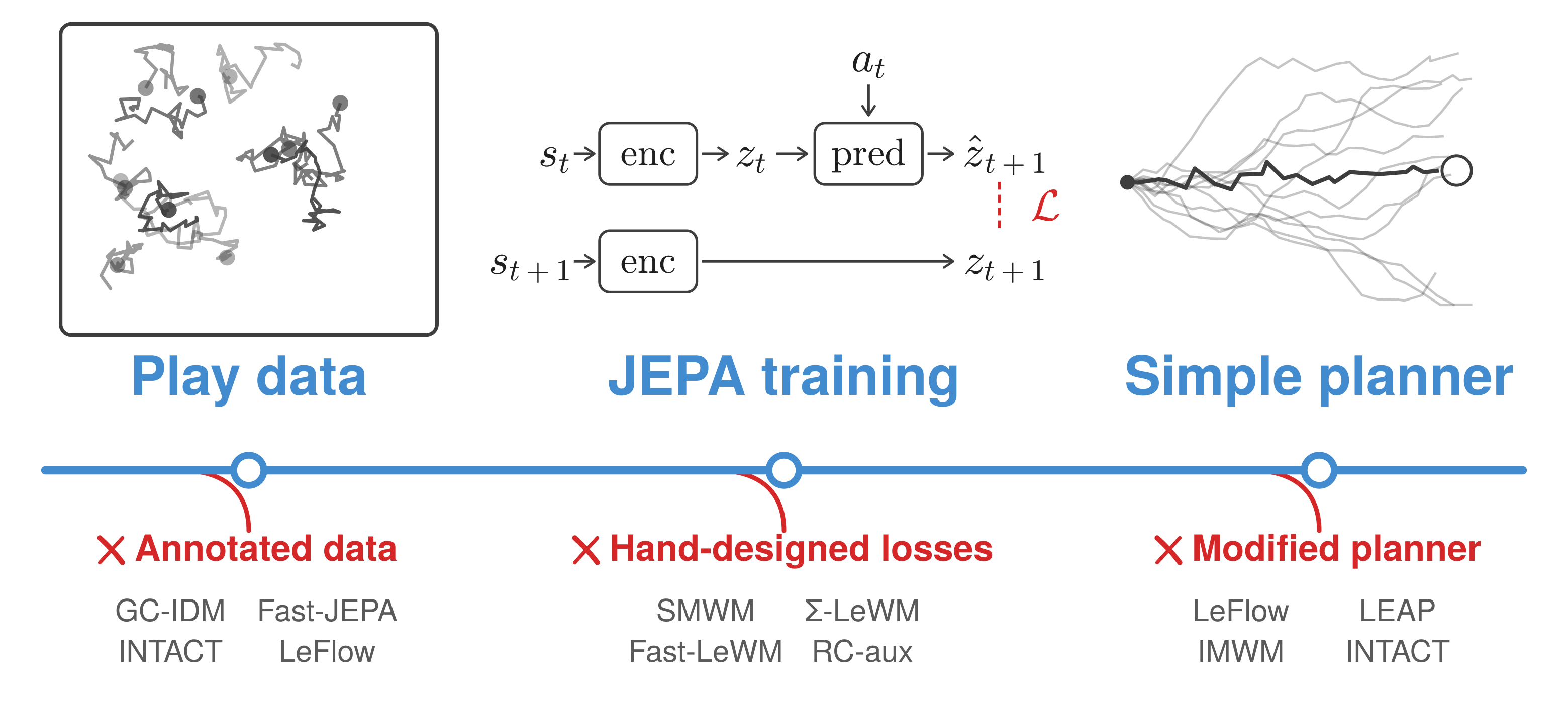}
        \caption{\textbf{Prior works modify the JEPA recipe for planning.}
    The \textcolor{oursblue}{JEPA recipe} relies on offline, task-agnostic data (e.g., play data) to train a WM with LeJEPA, and then uses the WM for decision-making via MPC.
    To improve downstream performance, \textcolor{red}{prior works} depart from this recipe, by using (1) privileged offline data, (2) hand-designed loss terms, or (3) learned planners.
    \Ours~complements the JEPA recipe with downstream control signals via post-training.}
    \label{fig:related}
\end{figure}

\paragraph{Latent Planning}
The latent space learned by JEPA WMs can be used for model-predictive control (MPC)~\citep{sobalLearningRewardFreeOffline2025, assran2025v, maes2026leworldmodel}.
In particular, LeWM~\citep{maes2026leworldmodel} adopts the cross-entropy method (CEM)~\citep{rubinstein2004cross}, a sampling-based MPC algorithm searching for the action sequence whose \emph{predicted} end-state latent \( \hat z_{\text{end}} \) minimizes the cost \( \mathcal C(z_g, \hat{z}_{\text{end}}) \) relative to a goal-state latent \( z_g \).
Despite their use for latent planning, JEPA WMs are not trained for downstream control, and instead solely focus on accurately modeling dynamics from data~\citep{zhouDINOWMWorldModels2025, maes2026leworldmodel}.
Since downstream planning outcomes are not differentiable with respect to the WM's parameters, a growing body of work seeks to specifically improve JEPA WMs for control via different heuristics, often departing from JEPA's minimal and principled recipe of using task-agnostic offline data to learn dynamics (Figure~\ref{fig:related}).

First, several works rely on \emph{(1) privileged offline data}, i.e., information that standard offline trajectories may not provide~\citep{sobalLearningRewardFreeOffline2025}, e.g., expert action demonstrations.
For instance,~\citep{phamLatentEnergyAction2026, gaoIMWMIntuitionModels2026, nguyenLatentGeometrySearch2026, sunINTACTIsomorphicIntenttoAction2026, zhangFastJEPAAdvancingSuccessLatency2026} reuse actions in the offline data as behavior to reproduce, and \citet{phamLatentEnergyAction2026} further rely on privileged information about the environment's state.
Imitating expert behaviors does raise success rates, but contradicts the premise of deriving behavior from task-agnostic data~\citep{sobalLearningRewardFreeOffline2025}.

Second, many works effectively intervene on Eq.~\eqref{eq:lejepa} by \emph{(2) hand-designing training objectives} for JEPA WMs.
For instance, SubJEPA~\citep{zhaoSubJEPASubspaceGaussian2026} replaces \sigreg{} on the full latent space with a fixed number of independent random, low-dimensional projections, while SMWM~\citet{ivashkovSensorimotorWorldModels2026} replaces \sigreg{} altogether, relying on inverse-dynamics modeling to prevent collapse.
Similarly,\(\Sigma\)-LeWM~\citep{zuSLeWMLearningWorld2026} complements the \emph{forward}-dynamics prediction of LeWM, with weighted \emph{backward}-, and \emph{inverse}-dynamics loss terms, whereas SALT~\citep{zhangOneStepAccuracyStateAffine2026} replaces single-step transition dynamics with multi-step predictions.
Along similar lines, Fast-LeWM~\citep{gaoFastLeWorldModel2026} replaces LeWM's autoregressive predictor with multi-horizon predictors, while RC-aux~\citep{liPredictiveNotPlannable2026} combines multi-horizon prediction with supervision for reachability under a finite action budget.
Although effective in some of the environments considered, these hand-designed objectives often lack generality across environments, and can be hard to justify.

Lastly, multiple works \emph{(3) modify or learn downstream planners}, thereby affecting how actions are selected at test time without necessarily improving the underlying WM.
For instance, NGC~\citep{youLatentWorldModels2026} replaces the Euclidean cost commonly used to rank candidate plans, \( \mathcal C_{L_2} \), with a geodesic cost \( \mathcal C_{\text{NGC}} \) given by the shortest path on a nearest-neighbor graph of training latents. 
Other works use reachability-discounted~\citep{liPredictiveNotPlannable2026} or consistency-penalized~\citep{gaoFastLeWorldModel2026} costs for planning.
Alternatively, prior works rely on high-capacity learned planners, refining action proposal by gradient descent~\citep{phamLatentEnergyAction2026}, or using retrieval-initialized search~\citep{gaoIMWMIntuitionModels2026}.
While effective, these methods may improve on downstream control without necessarily improving the underlying WM. 

\paragraph{Post-training}
Training foundation models on large, task-agnostic corpora, followed by post-training towards task-specific objectives, has become the dominant recipe in language modeling~\citep{ouyangTrainingLanguageModels2022, jaech2024openai, deepseek-aiDeepSeekR1IncentivizingReasoning2025}.
Post-training objectives, such as human preferences~\citep{ouyangTrainingLanguageModels2022} or verifiable task outcomes~\citep{shaoDeepSeekMathPushingLimits2024, deepseek-aiDeepSeekR1IncentivizingReasoning2025}, are typically non-differentiable, and are thus optimized with Reinforcement Learning (RL)~\citep{jaech2024openai}.
Indeed, RL applies naturally to post-training language models because these can be seen as policies themselves, with policy gradients following from the output tokens' log-likelihood under the model.
Yet, while training WMs on task-agnostic data is effectively well established~\citep{zhouDINOWMWorldModels2025, assran2025v, maes2026leworldmodel}, post-training WMs towards downstream control remains largely unexplored.
Alas, dynamics models expose no direct action interface as they only predict next states.
Post-training WMs with a policy in the loop would allow for tractable policy gradients, but would also result in mixed updates \( \nabla_{\textcolor{red}{\phi}, \textcolor{oursblue}{\theta}}\) to the \( \wm \), due to its dependency on \( \policy \) to drive actions (Figure~\ref{fig:ours-vs-theirs}).
Evolutionary Strategies (ES) sidestep the requirement of adding a policy module: as black-box optimizers, ES can update parameters without gradients~\citep{wierstra2014natural, salimans2017evolution, mania2018simple}.
However, naive ES typically draw a full-rank perturbation of the model weights, so memory and compute scale with both population and model size.
Hyperscale ES~\citep{sarkar2025evolution} propose applying low-rank perturbations to a base model, making training feasible for large populations of million- to billion-parameter scale models.
Building on this, we propose a post-training recipe for WMs directly incorporating downstream control performance into training---without a policy.

%% file: sections/03_method.tex
\Needspace{19\baselineskip}
\section{Method}
\label{sec:method}

\FloatBarrier 
\begin{figure}[t]
    \centering
    \includegraphics[width=\linewidth]{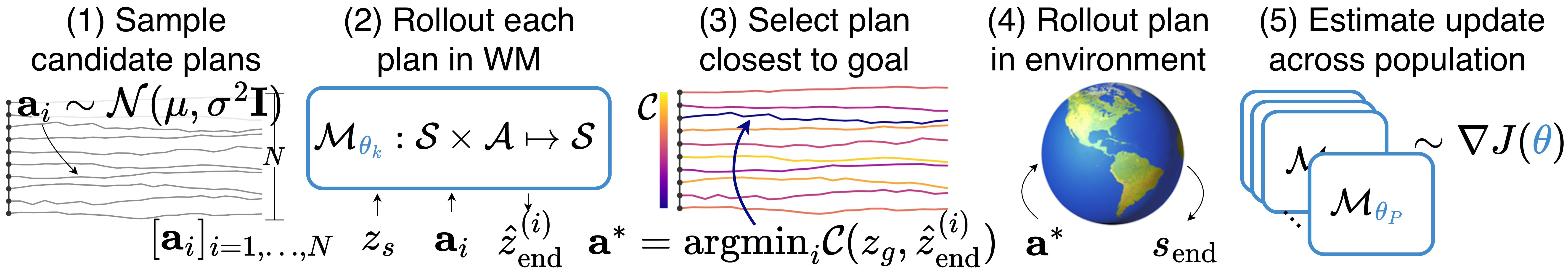}
    \caption{\textbf{Overview of \Ours.}
    From left to right: (1) planners sample \( N \) candidate action sequences \( \mathbf a_i \); (2) the WM predicts, from the same initial latent \( z_s \), the end-state latent \( \hat z_{\text{end}}^{(i)} \) of each sequence; (3) the planners select the plan \( \mathbf a^\star \) whose prediction lies closest to the goal latent \( z_g \) under the cost \( \mathcal C \); (4) the plan is executed in the environment, where the reached end state \( s_{\text{end}} \) determines the score of the candidate world model \( \mathcal M_{\textcolor{oursblue}{\theta_k}} \).
    Then, (5) we use the scores for the \( P \) candidate models to estimate the gradient \( \nabla J(\theta) \) and directly optimizing \( \theta \) for downstream control.}
    \label{fig:ours}
\end{figure}

\subsection{Policies may not need good world models, but planning does}
\label{sec:motivation}

Using downstream control performance to train a WM typically requires an external actor \( \policy \) that defines a tractable likelihood over actions.
With such a policy module, the parameters of both the WM \( \mathcal{M}_\theta \) and the actor \( \policy \) are optimized \textit{jointly}.
Given start and goal states \( (s_0, s_g) \) drawn from a task distribution \( \mathcal{D} \), the goal-conditioned actor \( \policy(\bullet \vert s_0, s_g, \wm) \) may query the WM to produce a sequence of actions \( \mathbf{a} \).
Executing \( \mathbf{a} \) under the true environment dynamics \( \mathcal{W} \) reaches the state \( \mathcal{W}(s_0, \mathbf{a}) \), and training maximizes
\begin{equation}
J(\theta, \phi) = - \mathbb{E}_{(s_0, s_g) \sim \mathcal{D},\, \mathbf{a} \sim \policy} \big[ \Vert \mathcal{W}(s_0, \mathbf{a}) - s_g \Vert \big]. \label{eq:wm-policy}
\end{equation}

\begin{wrapfigure}{r}{0.35\textwidth}
    \centering
    \vspace{-1.5em}
    \includegraphics[width=\linewidth]{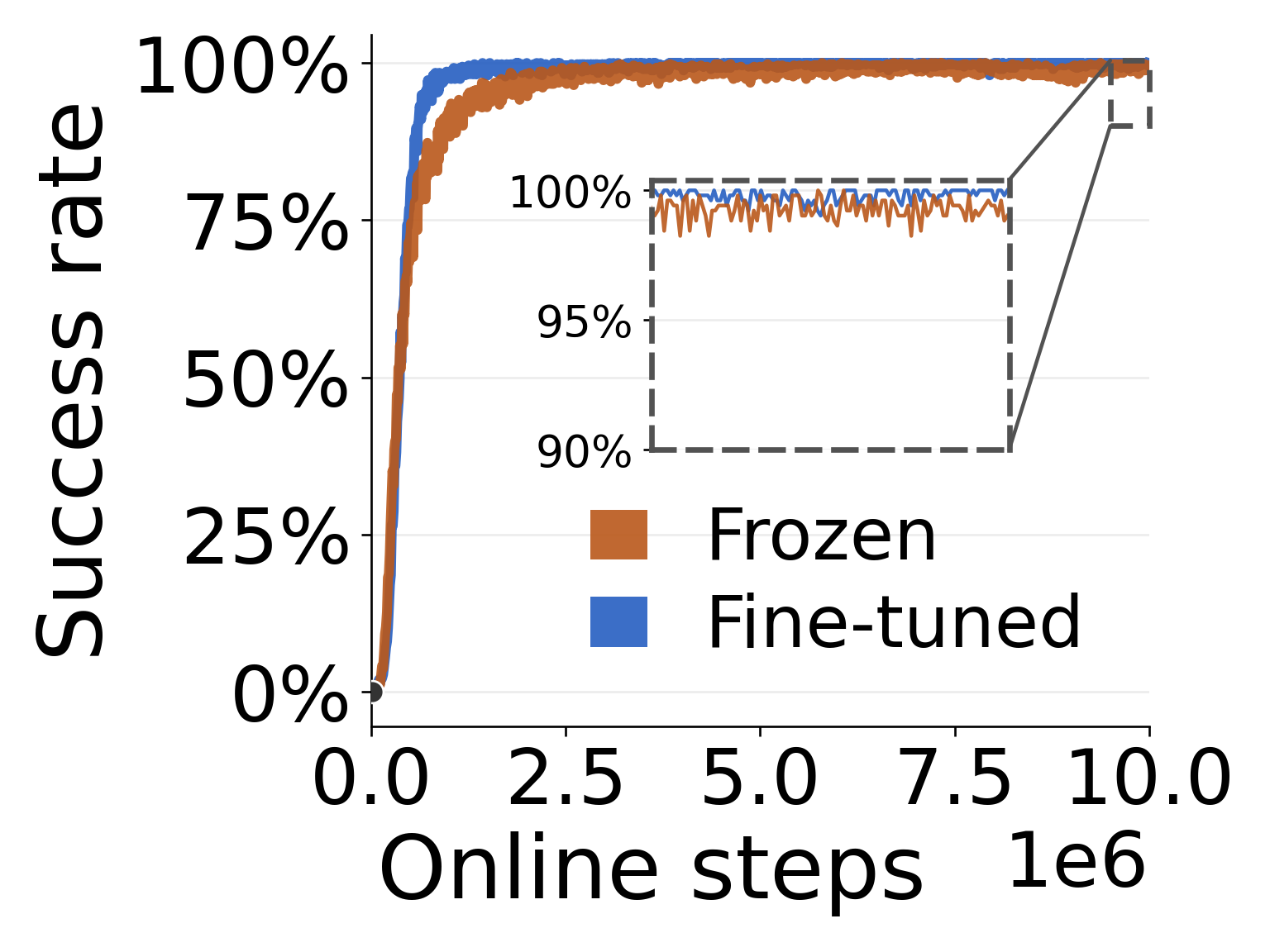}
    \caption{
    \textbf{Policies can exploit any WM.}
    External policy modules can learn to use a WM without needing to change it for better control.}
    \label{fig:policy-exploits}
\end{wrapfigure}

The actor \( \policy \) may query the world model \( \mathcal{M}_\theta \) to select actions, so that \( J \) depends on \( \theta \) only through \( \phi \).
However, a high-enough capacity actor \( \policy \) may learn to compensate for the WM's shortcomings without resolving them, optimizing Eq.~\ref{eq:wm-policy} by choosing \textit{better} actions under imprecise modeling, instead of improving \( \wm \).
We illustrate this with a toy experiment (Figure~\ref{fig:policy-exploits}, more details in Appendix~\ref{app:policy_exploits}), where we train an actor using PPO~\citep{schulmanProximalPolicyOptimization2017a} on features obtained from a pretrained WM~\citep{maes2026leworldmodel}.
In this setting, \( \policy \) queries only the WM encoder, whose features are learned end-to-end for dynamics prediction.
We optionally allow gradients from Eq.~\ref{eq:wm-policy} to update these features, fine-tuning the underlying encoder.
Although fine-tuning is effective for learning, both variants obtain similar performance with the same budget, which suggests that performance gains may come from learning \textit{how to use} the WM, rather than from necessarily improving it for control.

\WFclear
\noindent\begin{minipage}[t]{0.35\linewidth}
    \vspace{0pt}
    \captionsetup{type=figure}
    \centering
    \includegraphics[width=\linewidth]{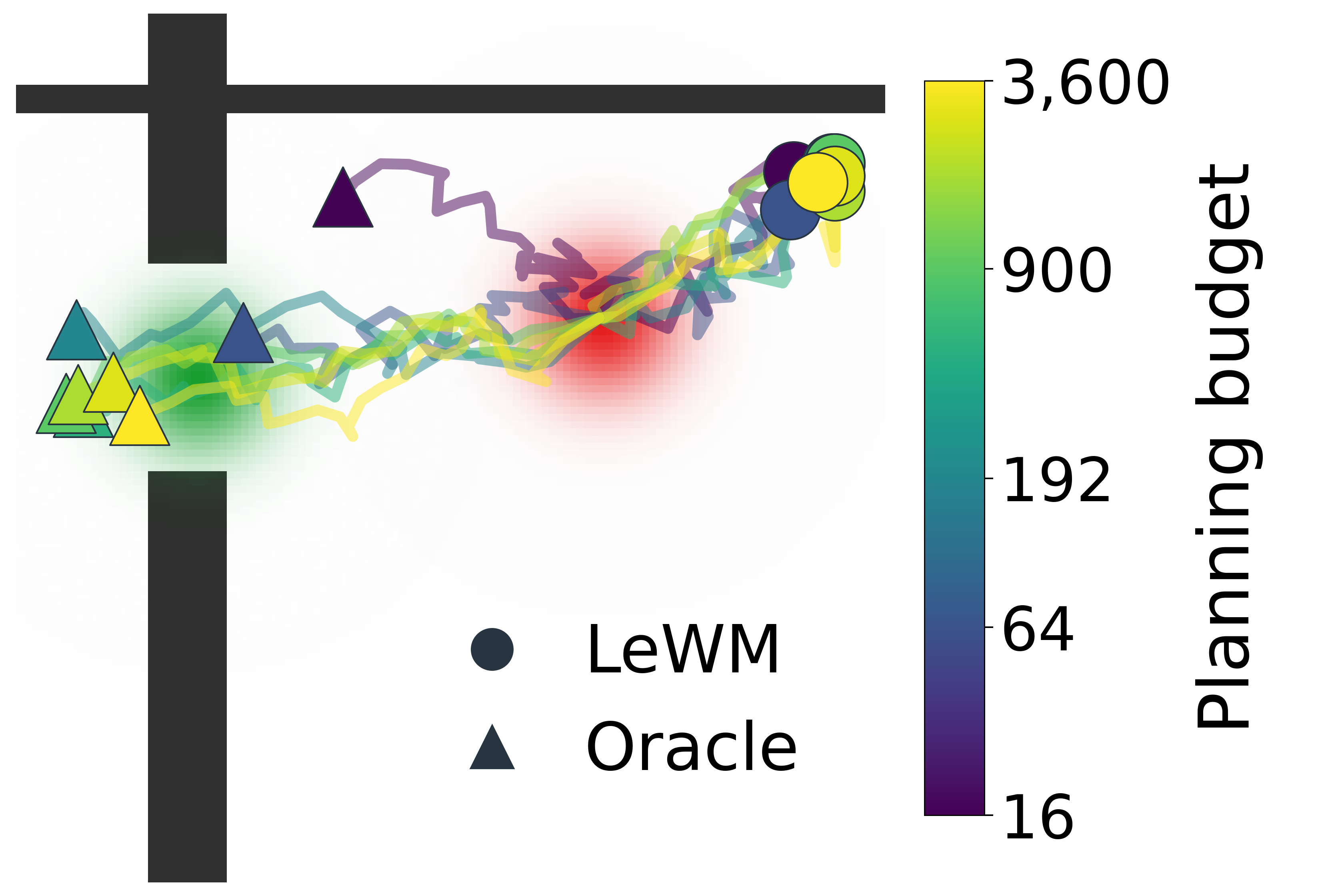}
    \caption{\textbf{WMs bottleneck control.}
    Across planning budgets, multiple trajectories solve \envname{TwoRoom}, conditional on the quality of the world model.}
    \label{fig:oracle}
\end{minipage}\hfill
\begin{minipage}[t]{\dimexpr0.65\linewidth-\columnsep\relax}
\vspace{0pt}
In contrast, planning \emph{without} an actor isolates the impact of the WM on downstream performance, as planners cannot co-adapt to exploit the WM's shortcomings.
Indeed, our method rests on the assumption that the WM, rather than the planner, is the bottleneck for better control.
We test this assumption in \envname{TwoRoom} (Figure~\ref{fig:oracle}, more details in Appendix~\ref{app:oracle_wm}), comparing a learned WM (LeWM~\citep{maes2026leworldmodel}) with an oracle whose encoder and predictor are given by the environment's simulator.
Under the same planning algorithm and matched planning budgets, planning with the oracle consistently yields successful action sequences, while planning with LeWM does not (Figure~\ref{fig:oracle}).
Therefore, the planner is not necessarily the bottleneck to better downstream performance, further motivating post-training WMs for control.
\end{minipage}\par

\subsection{Problem setting}
\label{sec:problem}

We post-train JEPA WMs for \emph{goal-conditioned} planning from images using \emph{online interaction} with the environment.
Given start and goal states \( s_0, s_g \) and pixel observations \( o_0, o_g \), planners use JEPA WM's to obtain
\begin{equation}
z_s = \enc{(o_0)}, \quad z_g = \enc{(o_g)}, \quad \hat z_{\text{end}}^{(i)} = \pred{(z_s, \mathbf a_i)},
\end{equation}
given a candidate action sequence \( \mathbf a_i \).
Planning algorithms then compare these predictions to \( z_g \) and execute the chosen path in the environment to obtain \( s_\text{end} \).
We assume no intermediate progress signal during rollouts: the environment returns a single, \emph{sparse} reward after \( T \) controls, namely the negative final distance to the goal,
\begin{equation}
    r_t = - \mathds{1}_{t = T} \, \Vert s_{\text{end}} - s_g \Vert.
\end{equation}

\paragraph{Tasks and objective}
We consider goal-conditioned planning tasks. 
A task consists of a start--goal pair \( (s_0, s_g) \), and rollouts succeed if, within \( T \) steps, the environment is in a state within a specific threshold \( \epsilon \) of the goal, \( \Vert s_{t \leq T} - s_g \Vert \leq \epsilon \).
Downstream control performance, i.e., the \emph{success rate}, is the fraction of successful rollouts over a set of \( M \) task pairs \( \{ (s_0^{(i)}, s_g^{(i)}) \}_{i=1}^{M} \).
As a surrogate for binary success within one rollout, we maximize the expected terminal reward
\begin{equation}
    J(\theta) = - \mathbb E_{(s_0, s_g)} \big[\Vert s_{\text{end}}(\theta) - s_g \Vert \big].
    \label{eq:control_objective}
\end{equation}
Here, \( s_{\text{end}}(\theta) \) is the state reached by executing the cost-minimizing plan according to \( \mathcal M_{\theta} \). 
This makes \( s_{\text{end}}(\theta) \) depend on the WM through the (non-differentiable) planner and the environment.
The WM only ever receive image frames as inputs, and the state-space distance is only ever used to score rollouts.

\subsection{Post-training without a policy}
\label{sec:post-training}

Effectively, \Ours~post-trains \( \wm \) for downstream control without policy gradients (Figure~\ref{fig:ours}).
Given a start state \( s_0 \) and a goal state \( s_g \), the planner searches for the horizon-\( H \) action sequence \( \mathbf a = (a_1, \dots, a_H) \) that minimizes the cost
\begin{equation}
    \mathcal C(\mathbf a) = \mathcal C_{L_2}(\hat z_{\text{end}}, z_g) = \Vert \hat z_{\text{end}} - z_g \Vert_2^2.
    \label{eq:planning_cost}
\end{equation}
In keeping with~\citet{maes2026leworldmodel}, we minimize Eq.~\eqref{eq:planning_cost} with CEM~\citep{rubinstein2004cross}, a sampling-based search with no learned parameters.
At each of \( I \) iterations, CEM samples \( N \) candidate sequences \( \mathbf a_1, \dots, \mathbf a_N \) from a Gaussian search distribution \( \mathcal N(\mu, \sigma^2 \mathbf I) \), computes their costs with \( \mathcal C \), and re-centers the search distribution on the \( K \) elite sequences of lowest cost.
After \( I \) iterations, the mean of the latest elite set, \( \mathbf a^\star \), is executed in the environment.

In practice, the predictor does not an action sequence to its end-state latent in a single call.
As in~\citet{maes2026leworldmodel}, the \( H \) controls are grouped into chunks \( \mathbf a_{(j)} = (a_{(j-1)c + 1}, \dots, a_{jc}) \) of \( c \) consecutive actions, and the predictor advances the latent one chunk at a time, conditioning on all the latents it has predicted so far:
\begin{equation}
    \hat z_0 = z_s, \qquad \hat z_j = \pred{(\hat z_{0:j-1}, \mathbf a_{(1:j)})}, \quad j = 1, \dots, H/c, \qquad \hat z_{\text{end}} = \hat z_{H/c}.
    \label{eq:autoregressive_rollout}
\end{equation}
Since each prediction is fed back as input to the following steps, errors made early in the rollout propagate to \( \hat z_{\text{end}} \), and the plan selected by CEM is only as good as the WM's multi-step predictions.
For instance, LeWM~\citep{maes2026leworldmodel} typically uses \( c = 5 \), so a horizon of \( H = 25 \) controls amounts to five autoregressive predictor calls.

As (1) CEM's sample-and-select procedure defines no tractable likelihood over actions and (2) the environment is assumed to not be differentiable, gradients for Eq.~\ref{eq:control_objective} are not readily available.
Our method relaxes the need for policy gradients and directly updates \( \wm \) using hyperscale ES~\citep{sarkar2025evolution}, maximizing Eq.~\eqref{eq:control_objective} directly using a pre-trained \( \wm[0] \).
At each post-training step \( n \), we perturb the base model \( \theta_n \) into a population of \( P \) candidates,
\begin{equation}
    \params{n}{k} = \theta_n + \nu E_{k}, \qquad k = 1, \dots, P,
    \label{eq:candidates}
\end{equation}
where \( \nu > 0 \) sets the perturbation scale. 
When the step \( n \) can be inferred or does not change in context, we use \( \theta_k \) instead of \( \params{n}{k} \) for brevity.
Following~\citet{sarkar2025evolution}, the perturbation \( E_k \) applied to matrix weights \( W \in \mathbb R^{d_{\text{out}} \times d_{\text{in}}} \) is \emph{low-rank},
\begin{equation}
    E_k = \tfrac{1}{\sqrt r}\, A_k B_k^\top,
    \label{eq:low_rank_noise}
\end{equation}
with \( A_k \in \mathbb R^{d_{\text{out}} \times r} \) and \( B_k \in \mathbb R^{d_{\text{in}} \times r} \) drawn independently.
Each candidate computes its forward pass without materializing the full perturbed weights, as
\begin{equation}
    (W + \nu E_k) x = W x + \tfrac{\nu}{\sqrt r} A_k (B_k^\top x).
\end{equation}
This improves memory utilization and approaches the arithmetic intensity of batched inference~\citep{sarkar2025evolution}.
At each post-training step, each perturbed candidate \( {\theta_k} \) is used by the planner on a minibatch \( \mathcal Q_n \subset \mathcal Q_{\text{train}} \) of \( Q \) tasks, sampled at each step independently. 
We can thus score each candidate WM \( \mathcal M_{\theta_k} \) with
\begin{equation}
    f(\theta_k) = - \frac{1}{Q} \sum_{q \in \mathcal Q_n} \big\Vert s_{\text{end}}^{(q)} - s_g^{(q)} \big\Vert,
    \label{eq:fitness}
\end{equation}
where \( s_{\text{end}}^{(q)} \) is the state reached by executing, on task \( q \), the plan selected with \( \mathcal M_{\theta_k} \).
The base model is then updated via
\begin{equation}
    \theta_{n+1} = \theta_n + \eta \sum_{k=1}^{P} f(\theta_n + \nu E_k) \, E_k,
    \label{eq:evolution_update}
\end{equation}
where \( \eta \) is the learning rate.
Up to a positive scale absorbed into \( \eta \), Eq.~\eqref{eq:evolution_update} estimates the gradient \( \nabla_{\textcolor{oursblue}{\theta}} J \) of a smoothed version of \( J \) from scalar evaluations alone~\citep{salimans2017evolution, sarkar2025evolution}: the WM is thus updated through the planner's sampling and selection, and through online rollouts, none of which needs to be differentiable.
In practice, we reduce the variance of updates using (1) antithetic sampling, evaluating perturbations along both the positive and negative directions for the same perturbation \( E_k \), and (2) fitness standardization:

\begin{equation}
    \theta_{n+1} = \theta_n + \eta \sum_{k=1}^{P/2}
    \frac{f_{\text{mirr},k}}{s_f}\, E_k,
    \qquad
    f_{\text{mirr},k} = f(\theta_n + \nu E_k) - f(\theta_n - \nu E_k),
    \label{eq:update_mirrored}
\end{equation}
where \( s_f \) is the standard deviation of the fitness values
across all \( P \) candidates at step \( n \).

%% file: sections/04_results.tex
\section{Results}
\label{sec:results}

\begin{figure}
    \centering
    \includegraphics[width=\linewidth]{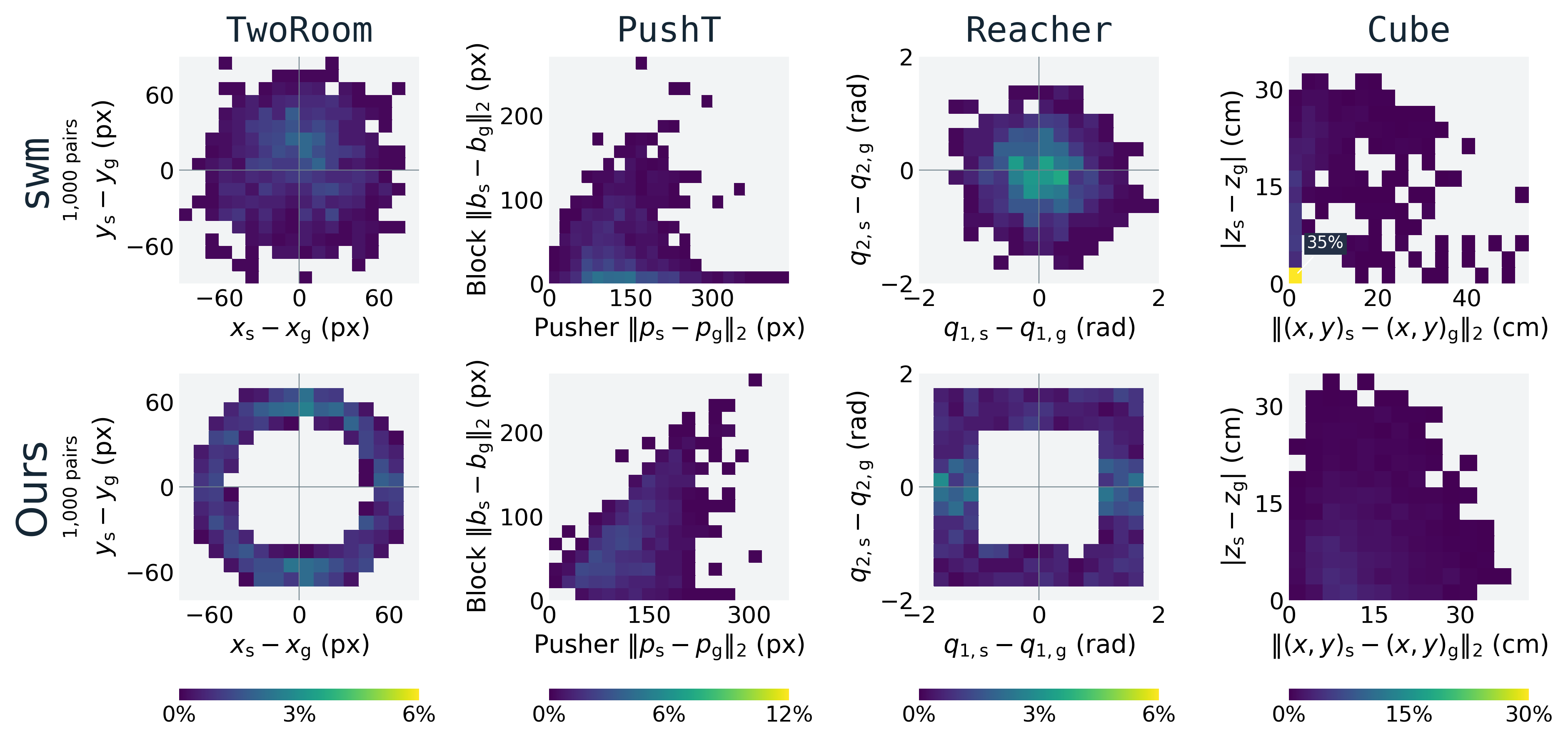}
    \caption{\textbf{Start--goal task empirical distributions across control environments.}
    Each column compares the empirical distribution of the benchmark pairs used by LeWM through \swm~with that of our 1,000 evaluation pairs.
    LeWM samples endpoints at a fixed temporal offset along pre-recorded trajectories, whereas our samplers define environment-specific task pairs, e.g., navigation in \envname{TwoRoom} filtered for minimum-displacement.}
    \label{fig:tasks}
\end{figure}

\paragraph{Challenging evaluation tasks}
We study four simulation environments as in~\citet{maes2026leworldmodel}: \envname{TwoRoom}~\citep{sobalLearningRewardFreeOffline2025}, \envname{PushT}~\citep{chi2023diffusion}, \envname{Reacher}~\citep{tassaDeepMindControlSuite2018}, and OGBench-Cube~\citep{parkOGBenchBenchmarkingOffline2025} (\envname{Cube}, for short).
To ensure a fair comparison with LeWM, most works discussed in Section~\ref{sec:related} reuse the same evaluation protocol of~\citet{maes2026leworldmodel}, implemented in \texttt{stable-worldmodel} (\swm, for short)~\citep{maesStableworldmodelPlatformReproducible2026}.
For each environment, \swm~generates evaluation tasks with a practical, two-stage sampling process: first (1) sample a trajectory \( \tau_j \) from the same offline dataset used to train LeWM, and (2) then a start index \( l \) within \( \tau_j \), setting \( s_0 = s_l \) and \( s_g = s_{l + \Delta t} \) for a fixed offset \( \Delta t \).
In practice, most works in~Section~\ref{sec:related} sample \( M = 50 \) such pairs using an offset of \( \Delta t = 25 \) control steps.
Since evaluation tasks are sampled from pre-recorded trajectories, they inherit the state distribution of the dataset, which can skew them towards easy tasks: in \envname{TwoRoom}, for instance, the dataset's turbulent trajectories result in 22\% of \swm~tasks having start and goal states so close that even a purely random controller can solve them (Table~\ref{tab:lewm-tasks-standard-plan}).
Subsequent works such as~\citet{sunINTACTIsomorphicIntenttoAction2026} or~\citet{youLatentWorldModels2026} diverge from \swm's protocol by altering the tasks through post-hoc analysis: \citet{sunINTACTIsomorphicIntenttoAction2026} audit their results on a variant that discards start--goal pairs already within the success threshold---keeps pairs just at the boundary---and~\citet{youLatentWorldModels2026} further discards \envname{TwoRoom} pairs whose start and goal lie in the same room.

Instead, we design goal-conditioned tasks directly with fixed samplers that are independent of trajectories, and exclude trivial tasks, e.g., \envname{TwoRoom} pairs that are too close (Figure~\ref{fig:tasks}).
We benchmark our method on a new set \( \mathcal Q_{\text{test}} \) of 1,000 tasks per environment, 20x the 50 typically used in~\citep{maes2026leworldmodel}, which reduces the variance of success-rate estimates and allows for a more meaningful comparison of methods.
We run our post-training method on a set \( \mathcal Q_{\text{train}} \) of 10,000 training tasks, and select hyperparameters on a disjoint set of \( \mathcal Q_{\text{val}} \) of 1,000 validation tasks.
Both \( \mathcal Q_{\text{train}} \) and \( \mathcal Q_{\text{val}} \) are in-distribution, but disjoint from \( \mathcal Q_{\text{test}} \).
We report results under both the original protocol of~\citet{maes2026leworldmodel} and ours.
Appendix~\ref{app:tasks} details how our training and evaluation tasks are sampled per environment.

\subsection{Post-training LeWM}
\label{sec:post-training-lewm}

\begin{figure}
    \centering
    \includegraphics[width=0.9\textwidth]{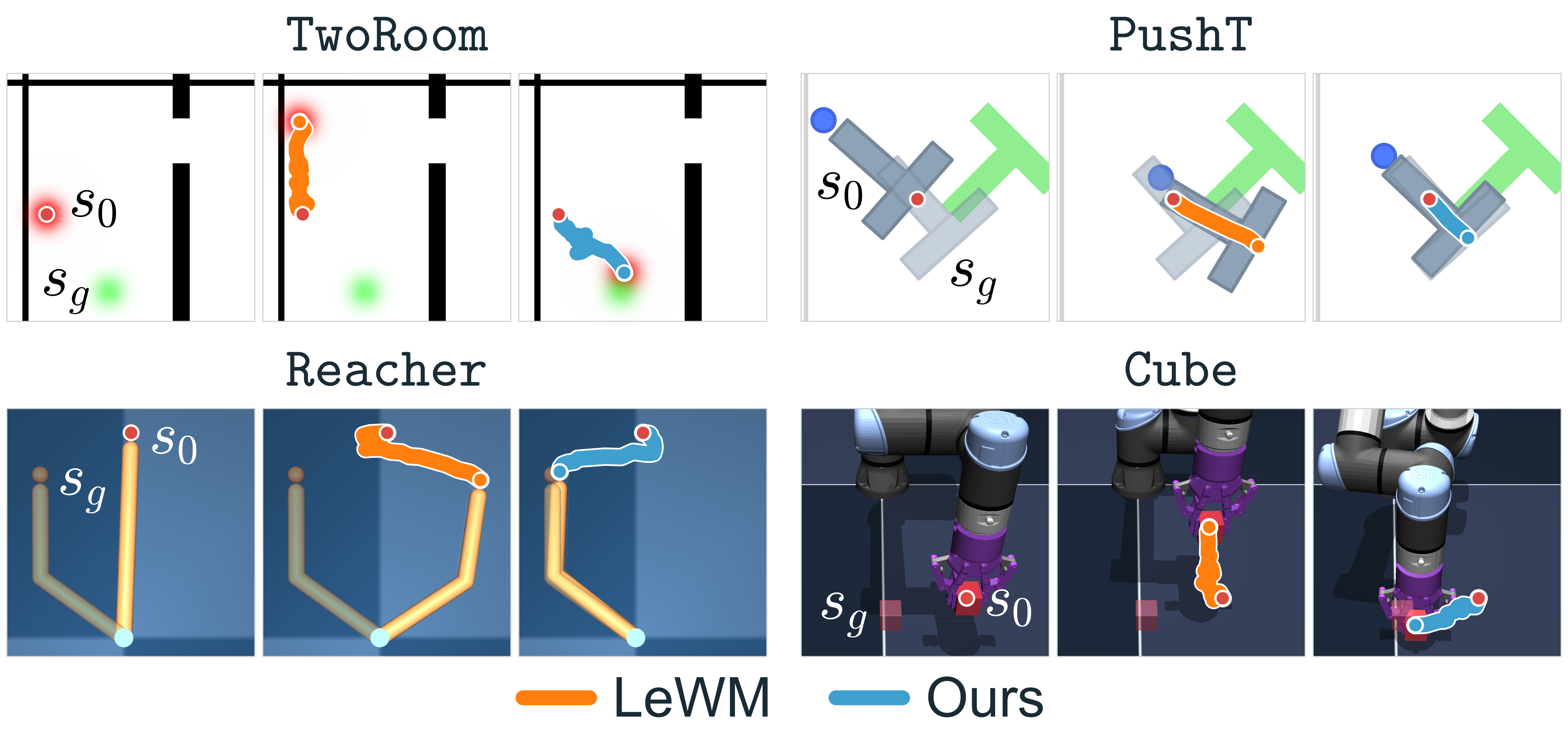}
    \caption{\textbf{Example rollouts of \Ours~versus LeWM on the same tasks.}
    For each environment, we show the start \( s_0 \) and goal state \( s_g \), while the second and third show the trajectory executed by the planner with LeWM and with \Ours, both using the same CEM planner under the \texttt{standard} budget.
    With LeWM, the planner stalls or moves away from the goal, whereas with \Ours~it reaches \( s_g \) in all four environments: \envname{TwoRoom}, \envname{PushT}, \envname{Reacher} and \envname{Cube}.}
    \label{fig:rollouts}
\end{figure}

We post-train LeWM with \Ours~using a population of \( P = 1{,}024 \) candidates and antithetic perturbations of rank \( r = 1 \), scoring each antithetic pair on a single task (\( Q = 1 \)) drawn at random from \( \mathcal Q_{\text{train}} \) using up to 50,000 updates.
We use the same recipe across environments, and only tune the learning rate \( \eta \) and the perturbation scale \( \nu \) for each of them.
In practice, we find \( \eta \) and \( \nu \) to be robust across environments, though we tune them separately (Appendix~\ref{app:best_models}).
During post-training, the planner used for updates operates under a stringent search budget, which we refer to as \texttt{low} (\( N = 64 \), \( K = 8 \), \( I = 3 \)), using a single open-loop plan, \( T = H = 25 \).
We ablate this design choice in Section~\ref{subsec:training_planning_budget}.
We evaluate all methods under the same evaluation protocol used in LeWM~\citep{maes2026leworldmodel}, which we refer to as \texttt{standard}: \( N = 300 \), \( K = 30 \) and \( I = 10 \) (30 in \envname{PushT}), with \( H = 25 \) and \( T = 50 \), i.e., two planning rounds, and repeat evaluation at our \texttt{low} planning budget in Section~\ref{sec:planning-efficiency}.
We report success rates on our evaluation tasks \( \mathcal Q_{\text{test}} \), and on the tasks released with~\citet{maes2026leworldmodel} in Appendix~\ref{app:lewm-tasks}.
We compare against all related works in Section~\ref{sec:related} that (1) rely on planning and (2) have released weights.

Post-training with \Ours~an average success rate of 88\% across four environments, on par with NGC (Figure~\ref{fig:spread-standard}). Crucially, \Ours~adapts the WM autonomously from downstream outcomes while retaining a general Euclidean planning cost, whereas NGC uses a modified cost based on a tuned graph of training latents.
While NGC achieves higher worst-case success rate, \Ours~ improves over LeWM in all four environments and achieves the highest success rates in \envname{Reacher} and \envname{Cube} (Table~\ref{tab:our-tasks-standard-plan}).
Figure~\ref{fig:rollouts} illustrates the effect of post-training on different environments at test time, using a shared \texttt{standard} budget: with LeWM, we find plans to stall or move away from the goal, whereas with \Ours~plans reach \( s_g \) in all four configurations.
Appendix~\ref{app:rollouts} shows more rollouts for each environment.

\input{tables/01_our_tasks_standard_plan}

\paragraph{Online baselines}
All baselines in Table~\ref{tab:our-tasks-standard-plan} learn from fixed offline datasets, whereas \Ours~allows for interaction with the environment. 
Therefore, its gains could stem from access to online data rather than from optimizing \( \wm \) for Eq.~\eqref{eq:control_objective}.
To separate the two, we introduce \emph{online} baselines that start from the same LeWM checkpoint, use the same hyper-parameter tuning procedure, and, like \Ours, update only the WM without external policy modules.
These baselines differ in how they use the downstream performance signal.
\emph{Online world-modeling} (\texttt{OWM}) ignores it, fine-tuning the WM with the JEPA objective of Eq.~\eqref{eq:lejepa} on rollouts collected with the same \texttt{low} planner as \Ours.
Its \emph{filtered} variant (\texttt{Filtered-OWM}) uses planning performance only to select the training data, fine-tuning on the top rollouts only.
\texttt{REINFORCE}~\citep{williamsSimpleStatisticalGradientfollowing1992} optimizes the WM for control performance directly, but requires a stochastic planner with a tractable likelihood.
CEM does not provide one; at each iteration, CEM selects the top-\( k \) candidates under the costs predicted by \( \wm \) via a hard, deterministic choice.
We therefore replace this selection with Gumbel-top-\( k \) sampling~\citep{koolStochasticBeamsWhere2019} over the candidates using a temperature parameter \( \tau > 0 \), so that the elite rankings \( \xi \) are sampled from a distribution \( p_{\theta, \tau} \) (\emph{soft}-CEM).
\texttt{REINFORCE} then optimizes \( \theta \) using the gradient of Eq.~\eqref{eq:control_objective} under soft-CEM,
\begin{equation}\label{eq:reinforce}
\nabla_\theta J_\tau(\theta) = \mathbb E_{(s_0, s_g),\, \xi \sim p_{\theta, \tau}} \big[ r_T(\theta) \, \nabla_\theta \log p_{\theta, \tau}(\xi) \big].
\end{equation}
In practice, we replace \( r_T \) with an advantage estimate, normalized within groups of rollouts as in GRPO~\citep{shaoDeepSeekMathPushingLimits2024}.
As \( \tau \) grows, the elite selection becomes increasingly random and less dependent on the costs predicted by \( \wm \), whereas as \( \tau \to 0 \), soft-CEM recovers CEM's deterministic selection, i.e., the planner used at evaluation.
\Ours~requires no such changes: by perturbing the WM's parameters rather than the planner's decisions, it can train WM through arbitrary deterministic planners, following
\begin{equation}
    \nabla_\theta J(\theta) = \tfrac{1}{\nu} \mathbb E_{(s_0, s_g),\, E \sim \mathcal N(0, \mathbf I)} \big[ \, r_T(\theta + \nu E) \, E \big].
\end{equation}

\begin{figure*}
  \centering
  \includegraphics[width=\linewidth]{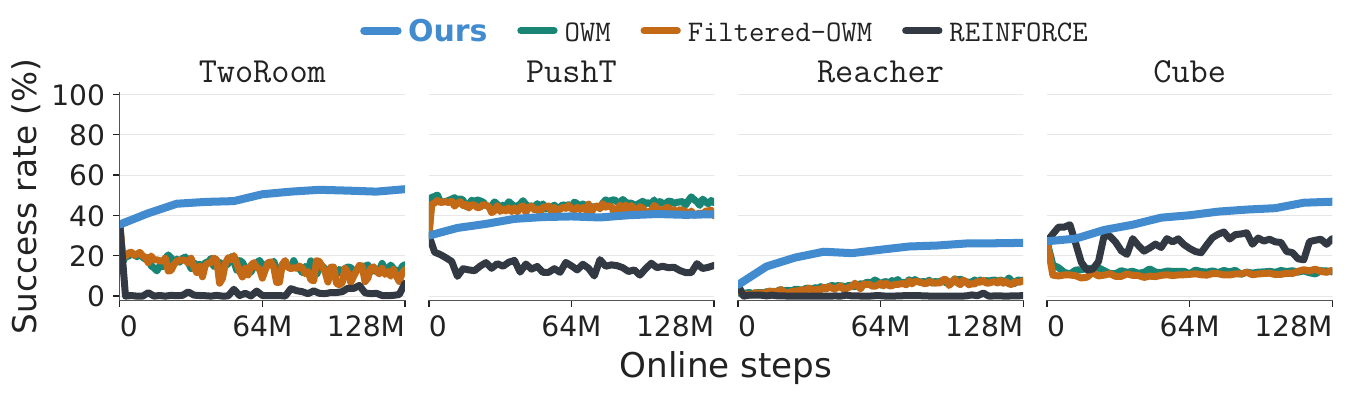}
  \caption{\textbf{Online adaptation at a matched interaction budget.} We compare \Ours{} with \texttt{OWM}, \texttt{Filtered-OWM}, and \texttt{REINFORCE} (\( \tau=0.05 \)) across environments. Each baseline curve shows the trial with the highest success rate after tuning on up to 128M online steps.}
  \label{fig:online-baselines}
\end{figure*}

Figure~\ref{fig:online-baselines} reports the success rate of each method throughout post-training, all evaluated with the same deterministic CEM planner after tuning (Appendix~\ref{app:online-baselines}).
In most environments, \texttt{OWM} and \texttt{Filtered-OWM} improve the pre-trained WM less than \Ours, or even degrade it: modeling the dynamics better, from more online data or from better trajectories, does not necessarily yield better planning.
We hypothesize that \texttt{OWM} improves planning only on \envname{PushT} because the planner's rollouts more closely resemble the goal-directed demonstrations used for pre-training.
This alignment may favor a form of indirect self-imitation, akin to the gains observed when robot policies are fine-tuned on their own successful rollouts.
\texttt{REINFORCE} also struggles and, in practice, may even erode the pre-trained WM weights, which we suggest may result from training through a nearly deterministic planner.
Using only rollout outcomes to guide its updates, \Ours~finishes with higher planning success than the pre-trained LeWM in all four environments.

\subsection{Planning efficiency}
\label{sec:planning-efficiency}

\begin{figure}
    \centering
    \includegraphics[width=\linewidth]{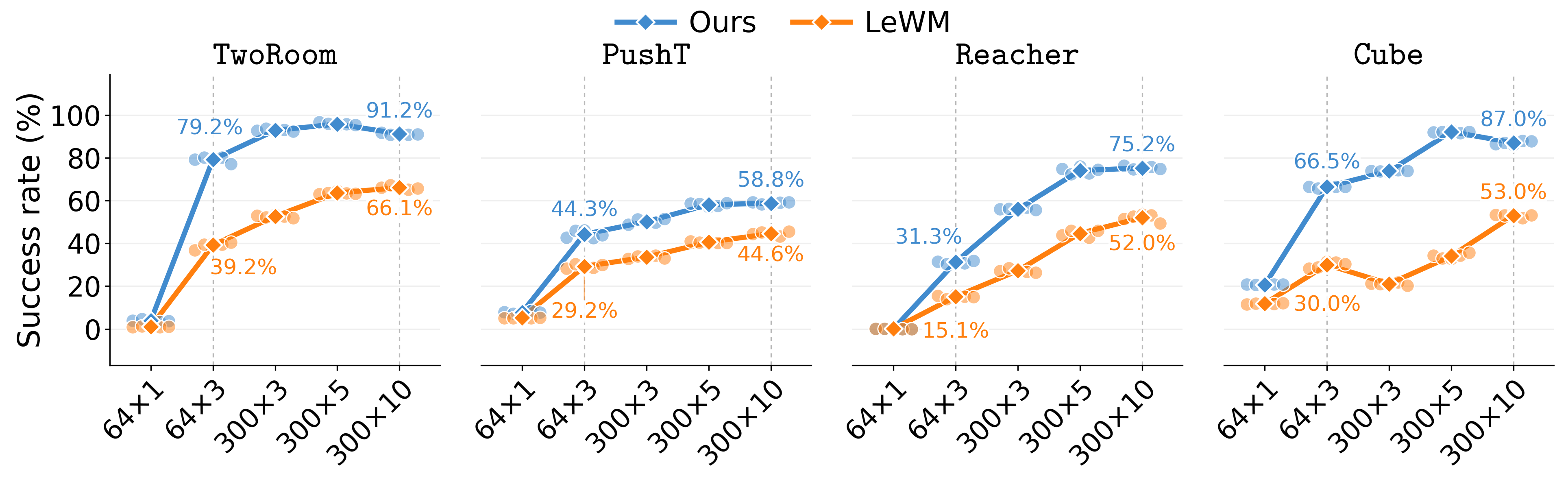}
    \caption{\textbf{Success rate as a function of the planning budget, without replanning (25 controls).}
    Budgets are candidates \( \times \) CEM iterations.
    Circles show individual planner seeds, and diamonds their mean over five seeds.
    \Ours~achieves higher mean success than LeWM in all four environments at every tested budget from \(64 \times 3\) to \(300 \times 10\).
    }
    \label{fig:pareto-25-controls}
\end{figure}

We evaluate all methods under the \texttt{low} budget used for post-training (Section~\ref{sec:post-training-lewm}), with \( T = H = 25 \).
We allow our planner to score 192 candidate sequences per episode instead of the 6,000 under \texttt{standard} (18,000 in \envname{PushT}), i.e., at least \( 31.25 \times \) less search.
\Ours~performs well under this smaller budget too (Table~\ref{tab:our-tasks-low-planner}), resulting in the highest average success rate across environments (Figure~\ref{fig:spread-low}).
Notably, its advantage over the strongest baseline in average success rate increases as the planning budget decreases.
As under \texttt{standard}, the gains of most baselines are skewed towards some environments, whereas our gains are general across environments.

We also sweep the evaluation planning budget from \( 64 \times 1 \) to \( 300 \times 10 \) with \( T = H = 25 \) (Figure~\ref{fig:pareto-25-controls}).
\Ours~outperforms LeWM at every budget, including the larger budgets it was not post-trained with, equipping standard LeWM with the capability to drive effective control. Indeed, the \texttt{low} planning budget enables 15Hz control, whereas the \texttt{standard} planning budget only allows for 5Hz.
In \envname{TwoRoom} and \envname{Cube}, \Ours~with \( 64 \times 3 \) even outperforms LeWM with \( 300 \times 10 \).
Appendix~\ref{app:eval_planning_budget} reports the same sweep using \( T = 50 \) controls, where this holds for across all four environments (Figure~\ref{fig:pareto-50}).

\input{tables/02_our_tasks_low_plan}

\FloatBarrier

\subsection{Training planning budget}
\label{subsec:training_planning_budget}

\begin{wrapfigure}{r}{0.42\linewidth}
  \centering
  \vspace{-2.5em}
  \includegraphics[width=\linewidth]{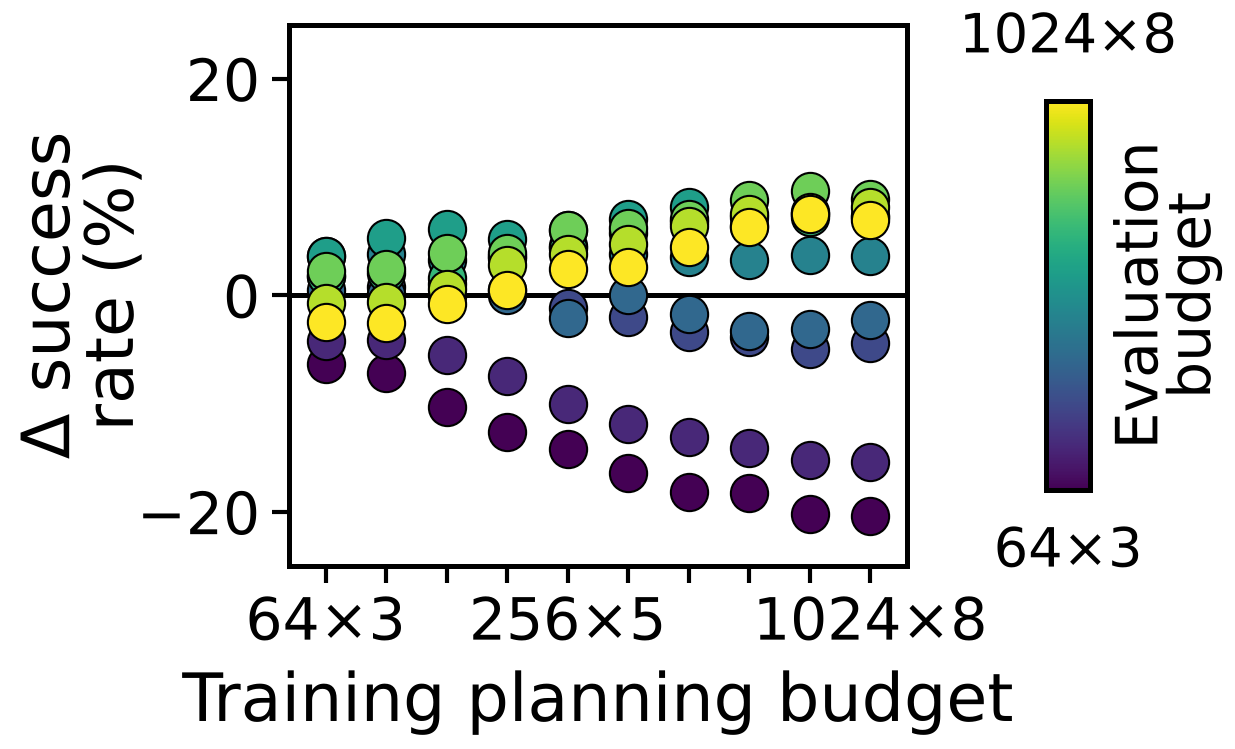}
  \caption{\textbf{Training with more planning induces reliance on more search.}
  Success under each evaluation budget (lighter is more search), minus the WM's mean over evaluation budgets. %
  Results are averaged over environments.}
  \label{fig:train-budget}
\end{wrapfigure}

We explore post-training WMs with \Ours~under ten training budgets, from \( 64 \times 3 \) to \( 1024 \times 8 \), and evaluate each resulting \( \wm \) under the same ten budgets (Figure~\ref{fig:train-budget}).

For each training budget, we report the success under each evaluation budget relative to its mean over all evaluation budgets, and averaged over environments.
We find WMs post-trained with more search perform better than those trained with less, but increasingly rely on their training planning budget: the larger the training budget, the more success drops under a more stringent evaluation.
Thus, beyond being practical, post-training with the \texttt{low} budget limits reliance, so that the WM itself, rather than search, drives performance.
We find this reliance effect to be the strongest in \envname{TwoRoom} and \envname{Cube}, and report the results per environment in Appendix~\ref{app:training-planning-budget}.

\WFclear
\Needspace{20\baselineskip}

\subsection{Training for control end-to-end}
\label{sec:end-to-end}

\begin{wrapfigure}{r}{0.44\linewidth}
  \centering
  \includegraphics[width=\linewidth]{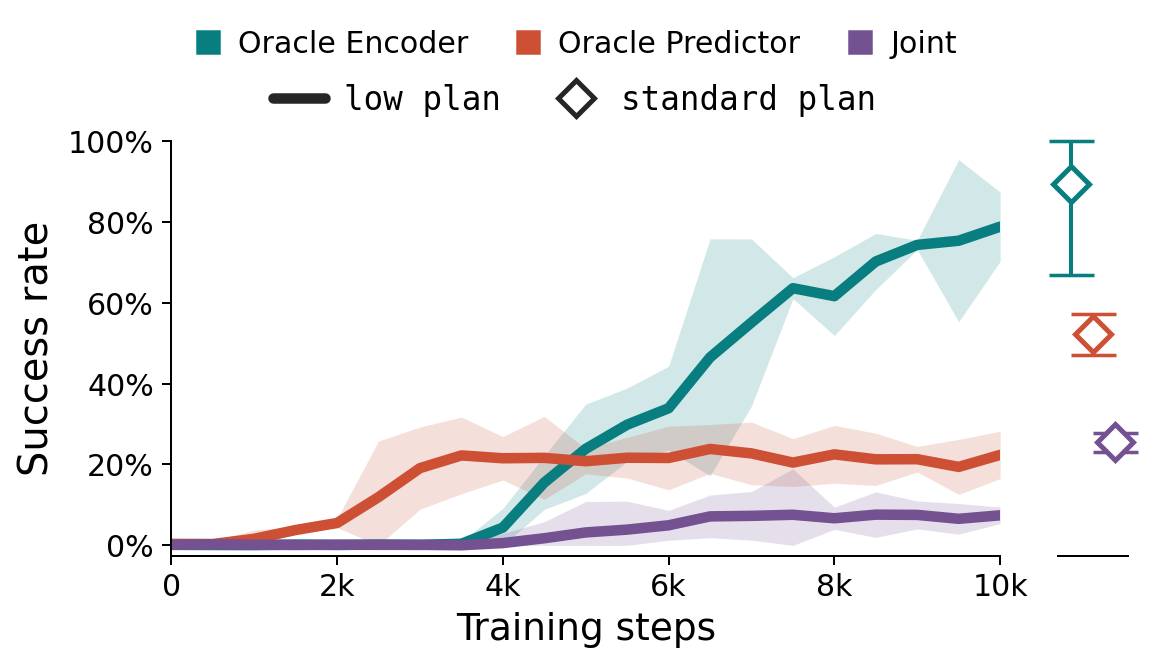}
    \caption{\textbf{End-to-end training for control may not prevent collapse.}
    On \envname{TwoRoom}, success is highest when learning only dynamics with a frozen state encoder.
    Results are averaged over three training seeds, with shading and error bars denoting $\pm 3$ standard deviations across seeds.}
  \label{fig:end-to-end}
\end{wrapfigure}

We now ask whether we can instead train a JEPA WM for control \emph{from scratch}, using the control objective of Eq.~\eqref{eq:control_objective} alone, without relying on any pre-trained representations.
We present this experiment in the \envname{TwoRoom} environment, training with the same \texttt{low} planning budget used for post-training.
For each training setting in this section, we sweep learning rate \( \eta \) and perturbation scale \( \nu \), and Figure~\ref{fig:end-to-end} illustrates the best setting we found, under three training seeds.
We find training the encoder and predictor jointly from random initialization to barely improve control within the allotted 10,000 updates (Figure~\ref{fig:end-to-end}).
Appendix~\ref{app:end-to-end} details the sweep.
JEPAs knowingly suffer from representation collapse, and employ a variety of methods (e.g., \sigreg) to prevent such failure mode. 
In our end-to-end experiment, however, we do not provide any training signal other than downstream control performance, and crucially employ no explicit collapse prevention.
Thus, we further explore training encoder and predictor from scratch in isolation, replacing the other with an oracle.
With an \emph{oracle encoder}, a fixed encoder module replaces learned state estimation, relying on the underlying simulator's state \( (x, y) \).
To match LeWM's 192-dimensional latent space, the oracle representation uses blocks of \( (x, -x, y, -y, 1, -1) \) broadcasted 32 times and \Ours~only trains the predictor.
With an \emph{oracle predictor}, the simulator's dynamics replace learned ones: they predict each next state directly in frame space via the simulator, and use the encoder to map the resulting end to its latent representation, so that \Ours~only trains the encoder.
We hypothesize the failure of jointly training for control to representation collapse: JEPA WMs are indeed trained to prevent collapse explicitly via \sigreg, whereas learning for control end-to-end has no such regularization effect.

\WFclear
\Needspace{20\baselineskip}

\subsection{Population scaling}
\label{sec:scaling_population}

\begin{figure}
    \centering
    \includegraphics[width=0.85\linewidth]{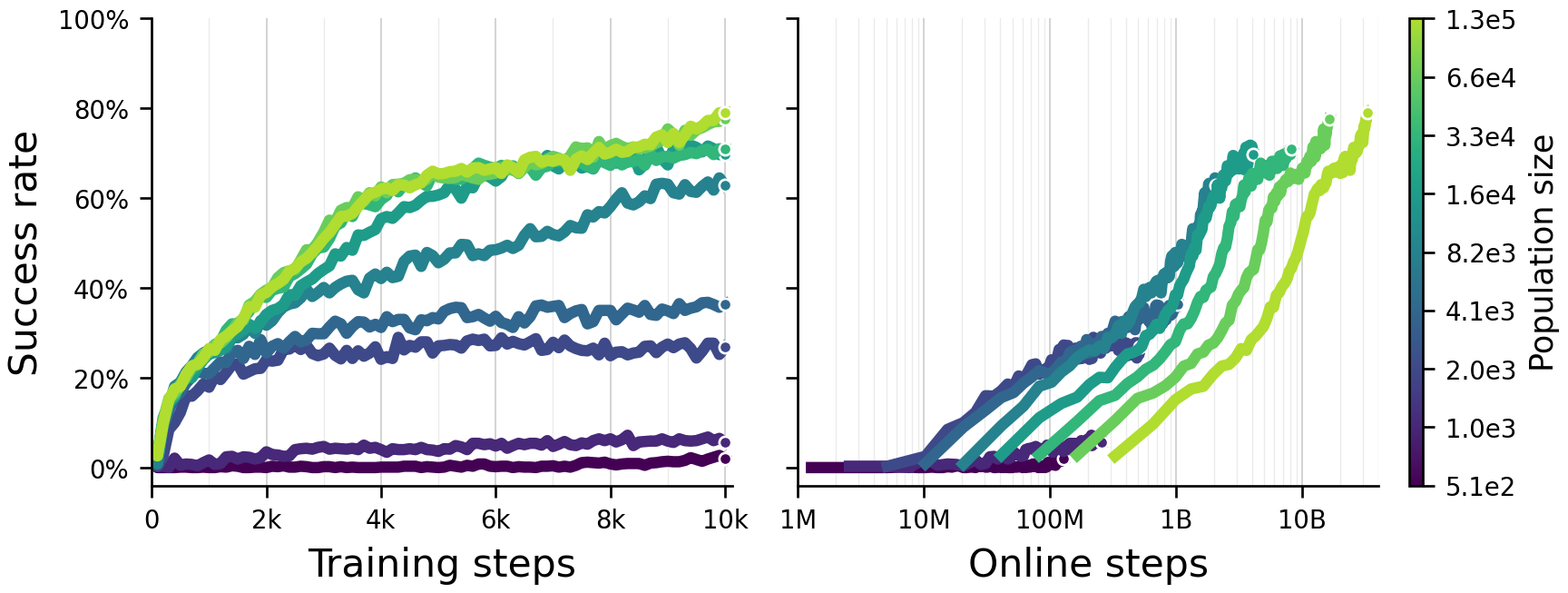}
    \caption{\textbf{Larger populations reach higher success, at a higher interaction cost.}
    All runs post-train the same LeWM in \envname{TwoRoom} from \( 64 \times 64 \) observations, with populations from 512 to 131,072 candidates.
    \textit{Left:} success against number of ES updates. 
    \textit{Right:} success against cumulative online steps (log scale). Each candidate runs one 25-step rollout per update, so an update costs \( 25P \) steps: smaller populations improve with fewer online steps but plateau sooner.}
    \label{fig:scaling}
\end{figure}

We now study how the population size \( P \), the main scaling parameter of \Ours, affects post-training.
Larger populations could improve post-training in two ways: each update (1) averages over more antithetic pairs, and (2) also collects more online data.
We investigate this by sweeping \( P \) from 512 to 131,072 in \envname{TwoRoom}, starting from the same LeWM checkpoint, and plot success against both ES updates and online steps (Figure~\ref{fig:scaling}).
Since our scaling analysis spans populations of up to 131,072 candidates, we reduce its computational cost by rendering observations at \( 64 \times 64 \), rather than at the native \( 224 \times 224 \) resolution used to pre-train LeWM~\citep{maes2026leworldmodel}.
Crucially, this choice discards no information about the task since \envname{TwoRoom} is natively defined at \( 64 \times 64 \).
However, it still places observations outside LeWM's training distribution, to which we attribute the near-zero initial success across runs.
Against ES updates, we find success rate to increase with population size (Figure~\ref{fig:scaling}).
Success generally increases with the population size, and the largest population reaches the highest success.
We can also visualize the same runs against online steps used by each run (Figure~\ref{fig:scaling}).
We find populations of 2,048 to 8,192 candidates are ahead of larger ones at a matched number of steps, but level off sooner, while larger populations keep improving.
Appendix~\ref{app:pop_scaling} details the sweep.

\Needspace{15\baselineskip}
\subsection{Robustness to more environments}
\label{sec:stenvs}

\begin{wrapfigure}{r}{0.35\textwidth}
  \centering
  \vspace{-3em}
  \includegraphics[width=\linewidth]{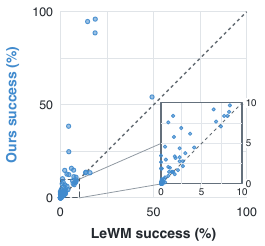}
  \caption{\textbf{Post-training gains extend to many environments.}
  Each point compares \Ours{} and LeWM on the same environment from \texttt{stable-envs} under the \texttt{low} planning budget.}
  \label{fig:stable-envs-success}
\end{wrapfigure}

Beyond the four canonical LeWM's environments, we test our method across a large suite of 80 environments across 11 different families including humanoid locomotion, maze navigation, and autonomous driving~\citep{bughanemStableenvsv1FastReproducible2026}.
For each of the 80 environments available in \texttt{stable-envs}~\citep{bughanemStableenvsv1FastReproducible2026} we generate trajectories to pretrain a separate LeWM checkpoint, which we then post-train with \Ours{} for 50,000 updates. 
All environments use the same learning rate and perturbation scale, obtained by averaging the settings selected on the original four environments (Appendix~\ref{app:best_models}), and use the same \texttt{low} planner for post-training.
We compare each frozen model with its last post-trained checkpoint on the same 1,000 validation tasks per environment, under the \texttt{standard} planning budget. 
Notably, with minimal tuning of the base LeWM checkpoints, as well as with no tuning of the hyperparameters, we find \Ours{} to significantly improves success in 52 of 80 environments under \texttt{standard} planner and in 62 of 80 environments (Figure~\ref{fig:stable-envs-success}) under the \texttt{low} planner.

\WFclear
\subsection{Beyond LeWM}
\label{sec:beyond-lewm}

Our experiments so far focus on LeWM, a compact LeJEPA WM with about 18M parameters~\citep{maes2026leworldmodel}, whose weights \Ours~post-trains in full.
We now ask whether \Ours~is limited to post-training (1) models based on LeJEPA, or (2) JEPA WMs in general.
In principle, it should be neither: \Ours~only uses scalar scores of the rollouts that the planner executes with the WM, and never relies on how the WM was trained, or on what it predicts.
We test our method on DINO-WM~\citep{zhouDINOWMWorldModels2025}, a larger JEPA-style WM that plans in the patch-feature space of a frozen, pre-trained DINOv2 encoder~\citep{oquabDINOv2LearningRobust2024a}.
DINO-WM's predictor has about 19M parameters~\citep{zhouDINOWMWorldModels2025} and its frozen encoder about 21M, so that the model is in total about 2.2\( \times \) as large as LeWM.
It also encodes each frame with about 200\( \times \) as many tokens as LeWM~\citep{maes2026leworldmodel}.
DINO-WM freezes the encoder to avoid collapse, and \Ours~only perturbs its action encoder and predictor.
Moreover, we assess the compatibility of our method with NanoWM~\citep{huangNanoWorldModels2026}, a generative WM that, unlike a JEPA, is grounded in pixel-reconstruction via diffusion.
The variant we use in this experiment, \texttt{NanoWM-64}, is an 18M-parameter model trained with diffusion forcing~\citep{chenDiffusionForcingNexttoken2024}, and generates future \( 64 \times 64 \) frames in the latent space of a frozen VAE~\citep{rombachHighResolutionImageSynthesis2022}.
The planner scores its candidates with the cost of Eq.~\eqref{eq:planning_cost} on these VAE latents, and \Ours~only perturbs the diffusion transformer.
As for LeWM, we keep \( P = 1{,}024 \), \( r = 1 \) and \( Q = 1 \), and only tune the learning rate \( \eta \) and perturbation scale \( \nu \) separately for each WM and environment.
We post-train DINO-WM and NanoWM, and evaluate the same checkpoints under both the \texttt{low} and \texttt{standard} planning budgets (Table~\ref{tab:beyond-lewm}) and include details on how each WM is used for planning in Appendix~\ref{app:beyond-lewm}.

Table~\ref{tab:beyond-lewm} reports success before and after post-training under both budgets.
We also complement these results with a paired statistical test to assess the significance of the improvement of our method.
We find \Ours~to improve DINO-WM in every environment under the \texttt{low} budget. 
Under the \texttt{standard} budget, \Ours~improves DINO-WM in \envname{Reacher} and \envname{Cube}, leaves \envname{TwoRoom} saturated and degrades \envname{PushT}.
We find that \Ours~significantly improves NanoWM in \envname{TwoRoom}, \envname{PushT} and \envname{Cube} under the \texttt{low} budget.
Under the \texttt{standard} budget, \Ours~significantly improves NanoWM in \envname{TwoRoom} and \envname{Cube}, while the improvement in \envname{PushT} is not statistically significant.
We find no significant change in \envname{Reacher} under either budget.
Neither WM needs changes to its architecture, suggesting that \Ours~is indeed not limited to either LeJEPA models nor to JEPAs at large.

\input{tables/03_beyond_lewm}

%% file: tables/01_our_tasks_standard_plan.tex
\begin{figure*}
  \centering
  \begin{tabular}{@{}p{.588\linewidth}@{\hspace{.02\linewidth}}p{.392\linewidth}@{}}
    \vspace{0pt}%
    \small\setlength{\tabcolsep}{2.5pt}%
    \begin{tabularx}{\linewidth}{@{}l*{4}{>{\centering\arraybackslash}X}@{}}
      \toprule
      \textbf{Method} & \envname{TwoRoom} & \envname{PushT} & \envname{Reacher} & \envname{Cube} \\
      \midrule
      \textbf{LeWM + \Ours} & $98.8_{\pm 0.4}$ & $65.3_{\pm 0.5}$ & \textbf{\boldmath $94.1_{\pm 0.6}$} & \textbf{\boldmath $93.3_{\pm 0.7}$} \\
      \midrule
      LeWM & $70.3_{\pm 0.2}$ & $63.8_{\pm 1.1}$ & $77.3_{\pm 1.3}$ & $56.6_{\pm 0.4}$ \\
      \rowcolor[gray]{0.95}
      Sub-JEPA & $91.2_{\pm 0.4}$ & \textbf{\boldmath $74.3_{\pm 0.8}$} & $75.8_{\pm 1.2}$ & $75.4_{\pm 0.4}$ \\
      SMWM & $90.3_{\pm 0.1}$ & $65.8_{\pm 0.3}$ & $42.6_{\pm 1.0}$ & $72.1_{\pm 0.8}$ \\
      \rowcolor[gray]{0.95}
      $\Sigma$-LeWM & $91.8_{\pm 0.4}$ & $68.0_{\pm 0.8}$ & $80.1_{\pm 0.4}$ & $86.3_{\pm 0.4}$ \\
      SALT & $82.5_{\pm 0.7}$ & $31.4_{\pm 1.2}$ & $76.4_{\pm 0.7}$ & $69.0_{\pm 0.8}$ \\
      \rowcolor[gray]{0.95}
      Fast-LeWM & $77.3_{\pm 0.5}$ & $73.1_{\pm 0.9}$ & $80.2_{\pm 0.6}$ & $66.1_{\pm 0.8}$ \\
      RC-aux & $91.0_{\pm 0.6}$ & $61.0_{\pm 1.0}$\textsuperscript{*} & $82.8_{\pm 1.0}$ & $60.2_{\pm 0.4}$ \\
      \rowcolor[gray]{0.95}
      NGC & \textbf{\boldmath $100.0_{\pm 0.0}$} & $73.1_{\pm 0.5}$ & $89.3_{\pm 0.4}$ & $89.7_{\pm 0.7}$ \\
      Random & $1.2_{\pm 0.4}$ & $3.7_{\pm 0.5}$ & $0.1_{\pm 0.1}$ & $11.2_{\pm 0.3}$ \\
      \bottomrule
    \end{tabularx}
    &
    \vspace{0pt}%
    \includegraphics[width=\linewidth]{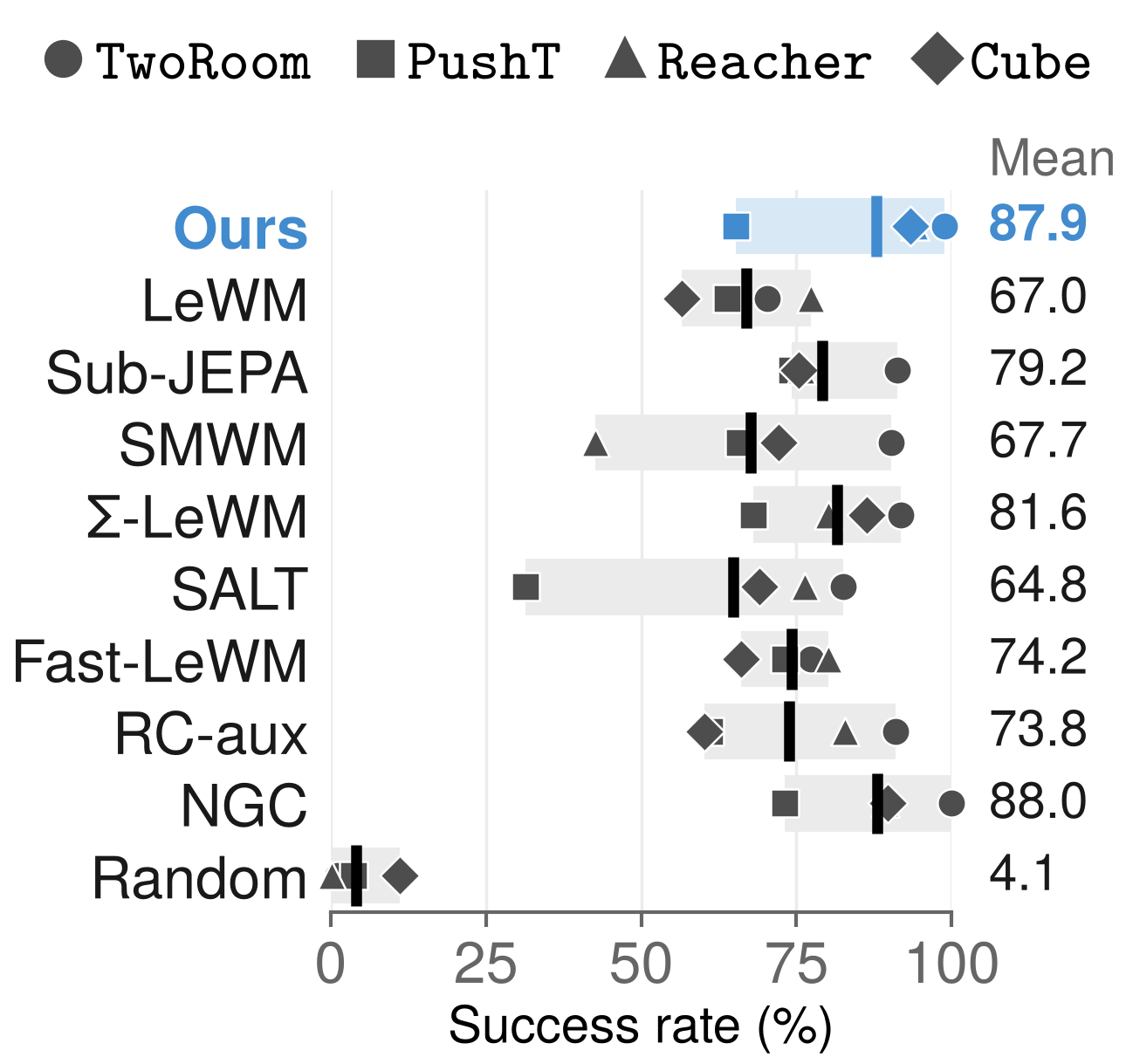}
    \\
    \captionof{table}{\textbf{Success rates (\%) on our evaluation tasks under the \texttt{standard} planning budget:} 300 candidates, 30 elites, 10 iterations (30 for \envname{PushT}) and 50 controls.
    1,000 tasks per environment.
    We report mean\(_{\pm \text{std}}\) success rate over five seeds; highlighting the best per environment in bold.
    \textsuperscript{*}Reproduced checkpoint.}
    \label{tab:our-tasks-standard-plan}
    &
    \captionof{figure}{\textbf{Spread of success rate across environments} under the \texttt{standard} budget. Bars span the worst to best environment, markers identify each environment, while ticks and numbers indicate the mean.}
    \label{fig:spread-standard}
  \end{tabular}
\end{figure*}

%% file: tables/02_our_tasks_low_plan.tex
\begin{figure*}
  \centering
  \begin{tabular}{@{}p{.588\linewidth}@{\hspace{.02\linewidth}}p{.392\linewidth}@{}}
    \vspace{0pt}%
    \small\setlength{\tabcolsep}{2.5pt}%
    \begin{tabularx}{\linewidth}{@{}l*{4}{>{\centering\arraybackslash}X}@{}}
      \toprule
      \textbf{Method} & \envname{TwoRoom} & \envname{PushT} & \envname{Reacher} & \envname{Cube} \\
      \midrule
      \textbf{LeWM + \Ours} & $79.2_{\pm 1.2}$ & $44.3_{\pm 1.8}$ & $31.2_{\pm 0.7}$ & \textbf{\boldmath $66.4_{\pm 0.4}$} \\
      \midrule
      LeWM & $39.2_{\pm 1.4}$ & $29.2_{\pm 0.9}$ & $15.1_{\pm 0.8}$ & $29.9_{\pm 1.3}$ \\
      \rowcolor[gray]{0.95}
      Sub-JEPA & $71.4_{\pm 1.2}$ & $34.7_{\pm 1.0}$ & $17.9_{\pm 0.8}$ & $43.7_{\pm 0.6}$ \\
      SMWM & $85.3_{\pm 0.4}$ & \textbf{\boldmath $50.0_{\pm 1.3}$} & $15.5_{\pm 1.3}$ & $20.8_{\pm 1.0}$ \\
      \rowcolor[gray]{0.95}
      $\Sigma$-LeWM & $74.1_{\pm 0.9}$ & $45.0_{\pm 0.9}$ & $18.3_{\pm 0.6}$ & $38.9_{\pm 0.9}$ \\
      SALT & $60.2_{\pm 1.6}$ & $38.2_{\pm 0.5}$ & $23.7_{\pm 1.4}$ & $37.7_{\pm 0.7}$ \\
      \rowcolor[gray]{0.95}
      Fast-LeWM & $53.1_{\pm 1.1}$ & $41.9_{\pm 0.7}$ & $18.4_{\pm 0.9}$ & $34.2_{\pm 0.4}$ \\
      RC-aux & $68.6_{\pm 1.8}$ & $25.0_{\pm 1.3}$\textsuperscript{*} & $25.7_{\pm 0.8}$ & $34.7_{\pm 0.9}$ \\
      \rowcolor[gray]{0.95}
      NGC & \textbf{\boldmath $95.6_{\pm 0.8}$} & $31.4_{\pm 0.7}$ & \textbf{\boldmath $34.6_{\pm 1.1}$} & $42.9_{\pm 1.6}$ \\
      Random & $0.0_{\pm 0.1}$ & $1.1_{\pm 0.3}$ & $0.0_{\pm 0.0}$ & $7.4_{\pm 0.6}$ \\
      \bottomrule
    \end{tabularx}
    &
    \vspace{0pt}%
    \includegraphics[width=\linewidth]{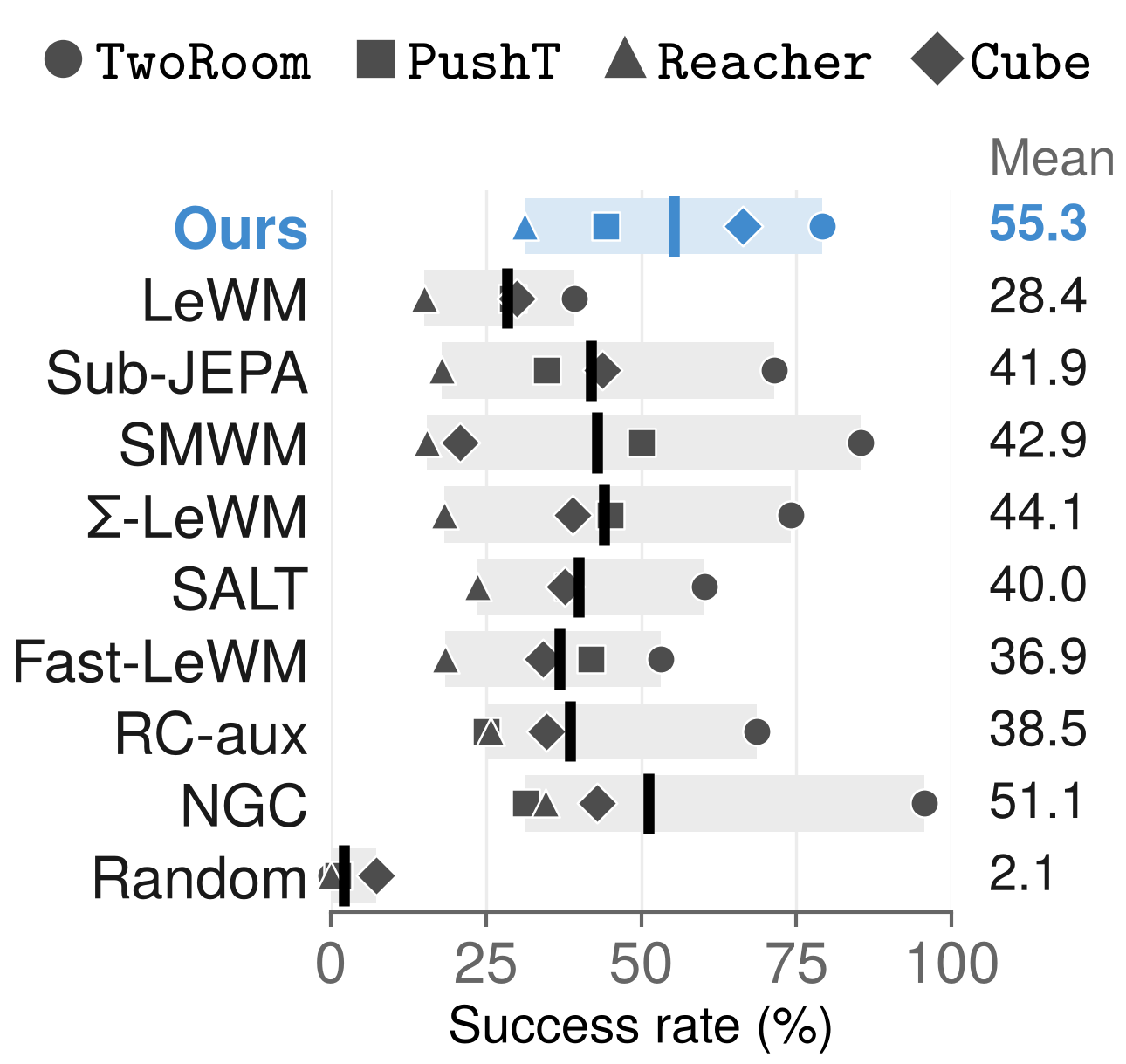}
    \\
    \captionof{table}{\textbf{Success rates (\%) on our evaluation tasks under the \texttt{low} planning budget:} 64 candidates, 8 elites, 3 iterations and 25 controls.
    We report mean\(_{\pm \text{std}}\) success rate over five planning seeds and the best per environment in bold.
    \textsuperscript{*}Reproduced checkpoint.}
    \label{tab:our-tasks-low-planner}
    &
    \captionof{figure}{\textbf{Spread of success rate across environments} under the \texttt{low} budget. Bars span the worst to best environment, markers identify each environment, while ticks and numbers indicate the mean.}
    \label{fig:spread-low}
  \end{tabular}
\end{figure*}

%% file: tables/03_beyond_lewm.tex
\begin{table}
  \centering
  \caption{\textbf{Success rates (\%) of DINO-WM and NanoWM before and after post-training with \Ours.}
  We report the average success rates$_{\pm \text{std}}$ over five planner seeds per environment, highlighting our \textcolor{oursblue}{\textbf{gains}}.
  We assess improvement across tasks with a two-sided paired $t$-test on each task's five-seed average, and use $^{\dagger}$ to mark changes with insufficient evidence of improvement ($p\geq 0.005$).
  NanoWM on \envname{Reacher}@64x3, $p\approx0.7$, DINO-WM on \envname{TwoRoom}@300x10, $p\approx0.32$, NanoWM on \envname{PushT}@300x30, $p\approx0.0094$, NanoWM on \envname{Reacher}@300x10, $p\approx0.18$.}
  \label{tab:beyond-lewm}
  \small
  \renewcommand{\arraystretch}{1}
  \newcommand{\beyondCenterNumber}[1]{%
    \raisebox{\dimexpr(\ht\strutbox-\dp\strutbox-\height+\depth)/2\relax}{#1}}
  \setlength{\tabcolsep}{3pt}
  \begin{tabular}{@{}lcccc@{}}
    \toprule
    \textbf{Method} & \envname{TwoRoom} & \envname{PushT} & \envname{Reacher} & \envname{Cube} \\
    \midrule
    \multicolumn{5}{@{}l}{\texttt{low} planner \textit{(64x3, 25 controls)}} \\
    DINO-WM & \beyondCenterNumber{$96.3_{\pm 0.6}$} & \beyondCenterNumber{$33.1_{\pm 0.5}$} & \beyondCenterNumber{$13.0_{\pm 1.5}$} & \beyondCenterNumber{$19.4_{\pm 1.2}$} \\
    \rowcolor[gray]{0.95}
    DINO-WM + \Ours & \beyondCenterNumber{$99.4_{\pm 0.3}$\,\textcolor{oursblue}{\textbf{\boldmath$(+3.1)$}}} & \beyondCenterNumber{$48.0_{\pm 1.4}$\,\textcolor{oursblue}{\textbf{\boldmath$(+14.9)$}}} & \beyondCenterNumber{$22.9_{\pm 1.4}$\,\textcolor{oursblue}{\textbf{\boldmath$(+9.9)$}}} & \beyondCenterNumber{$35.8_{\pm 0.7}$\,\textcolor{oursblue}{\textbf{\boldmath$(+16.4)$}}} \\
    NanoWM & \beyondCenterNumber{$67.4_{\pm 0.9}$} & \beyondCenterNumber{$12.4_{\pm 1.0}$} & \beyondCenterNumber{$11.4_{\pm 0.4}$} & \beyondCenterNumber{$23.1_{\pm 1.1}$} \\
    \rowcolor[gray]{0.95}
    NanoWM + \Ours & \beyondCenterNumber{$73.0_{\pm 1.0}$\,\textcolor{oursblue}{\textbf{\boldmath$(+5.6)$}}} & \beyondCenterNumber{$16.8_{\pm 1.1}$\,\textcolor{oursblue}{\textbf{\boldmath$(+4.5)$}}} & \beyondCenterNumber{$11.2_{\pm 0.5}$\,\textcolor{oursblue}{\textbf{\boldmath$(-0.2^{\dagger})$}}} & \beyondCenterNumber{$47.9_{\pm 0.9}$\,\textcolor{oursblue}{\textbf{\boldmath$(+24.8)$}}} \\
    \midrule
    \multicolumn{5}{@{}l}{\texttt{standard} planner \textit{(300x10, 50 controls)}} \\
    DINO-WM & \beyondCenterNumber{$100.0_{\pm 0.0}$} & \beyondCenterNumber{$85.4_{\pm 0.4}$} & \beyondCenterNumber{$72.9_{\pm 1.5}$} & \beyondCenterNumber{$38.6_{\pm 1.1}$} \\
    \rowcolor[gray]{0.95}
    DINO-WM + \Ours & \beyondCenterNumber{$100.0_{\pm 0.0}$\,\textcolor{oursblue}{\textbf{\boldmath$(+0.0^{\dagger})$}}} & \beyondCenterNumber{$71.9_{\pm 0.7}$\,\textcolor{oursblue}{\textbf{\boldmath$(-13.5)$}}} & \beyondCenterNumber{$76.2_{\pm 1.2}$\,\textcolor{oursblue}{\textbf{\boldmath$(+3.3)$}}} & \beyondCenterNumber{$72.4_{\pm 0.5}$\,\textcolor{oursblue}{\textbf{\boldmath$(+33.8)$}}} \\
    NanoWM & \beyondCenterNumber{$92.1_{\pm 0.2}$} & \beyondCenterNumber{$19.0_{\pm 1.1}$} & \beyondCenterNumber{$39.8_{\pm 1.3}$} & \beyondCenterNumber{$49.3_{\pm 1.0}$} \\
    \rowcolor[gray]{0.95}
    NanoWM + \Ours & \beyondCenterNumber{$96.6_{\pm 0.2}$\,\textcolor{oursblue}{\textbf{\boldmath$(+4.5)$}}} & \beyondCenterNumber{$21.8_{\pm 0.9}$\,\textcolor{oursblue}{\textbf{\boldmath$(+2.8^{\dagger})$}}} & \beyondCenterNumber{$38.6_{\pm 1.3}$\,\textcolor{oursblue}{\textbf{\boldmath$(-1.3^{\dagger})$}}} & \beyondCenterNumber{$71.9_{\pm 0.9}$\,\textcolor{oursblue}{\textbf{\boldmath$(+22.6)$}}} \\
    \bottomrule
  \end{tabular}
\end{table}

%% file: sections/05_conclusions.tex
\section{Conclusions}
\label{sec:conclusion}

World models are typically evaluated on downstream decision making performance, yet they are never explicitly trained to plan.
We show that we can directly post-train WMs for control by relaxing the need for a differentiable objective using zeroth-order methods.
We present a method for post-training WMs without external policy modules that do make downstream performance differentiable, but that may compensate for the WM's inaccuracies without addressing them.
Instead, we propose post-training WMs for control by perturbing a base WM's weights, scoring each perturbation by its downstream performance, and then updating the base model for better control (\Ours).
In principle, this allows to work with non-differentiable objectives such as observed outcomes without relying on a policy module, making it possible to attribute every gain to the WM alone.
Tuning only the learning rate and perturbation scale per environment, \Ours~improves on pre-trained LeWM in all four environments, and achieves higher average success than baselines with hand-designed auxiliary losses under both planning budgets, and outperforms online world-modeling baselines in most environments at a matched interaction budget.
We demonstrate that post-trained WMs achieve the highest average success rate across multiple environments under both planning budgets, with a larger advantage over prior methods under a more stringent planning budget.
Lastly, we show that the same recipe for end-to-end post-training of latent WMs can also meaningfully improve WMs using frozen components (e.g., DINO-WM), or reconstruction grounding (e.g., NanoWM).
Rather than adding heuristics deemed useful for control a priori, we let downstream performance influence the training process itself.

\paragraph{Limitations and future work}
Our recipe relies on online interaction with the environment, and future work will investigate purely offline variants to mitigate the reliance on accessing a simulator of the downstream environment.
Further, we post-train on the terminal distance to the goal at the end of a rollout, rather than on binary success labels, and incorporating exclusively sparse and binary feedback is a natural next step for our method.
Finally, we study CEM, a simple and widely used planner that natively limits the potential of the planning module to compensate for inaccuracies in the WM, and future work will integrate other planning routines and test \Ours~across them.

Much as frontier language models are pre-trained and then post-trained into capable agents, scaling \Ours~to larger WMs, more planners and multi-task settings may do the same for world models: a Bitter Lesson for post-training world models without the heuristics.

%% file: sections/06_appendix.tex
\section{Contribution statement}

\textcolor{oursblue}{\textbf{FC}} ideated the method, designed experiments and baselines, wrote the paper, and led the project. 
\textcolor{oursblue}{\textbf{TB}} joined the project at a later stage, with significant contributions to baseline comparisons, paper-writing, and task-set development, together with evaluating the method across additional world model architectures and environments.
\textbf{JHa} worked on extending our method to other zeroth-order optimization methods.
\textbf{AG} and \textbf{UB} provided feedback on the method and paper.
\textbf{LM} provided conceptual feedback in the early phases of the project.
\textbf{BS} and \textbf{MF} provided significant guidance on zeroth-order optimization.
\textbf{JF}, \textbf{JHe} and \textbf{IP} supervised the project.

\section{Planning with JEPA WMs}
\label{app:planning}

\begin{table}[t!]
    \centering
    \small
    \renewcommand{\arraystretch}{1.2}
    \rowcolors{2}{gray!12}{white}
    \begin{tabularx}{\linewidth}{>{\raggedright\arraybackslash}p{0.28\linewidth}CCCC}
        \toprule
        \textbf{Method} & \textbf{Annotated data} & \textbf{Hand-designed losses} & \textbf{Modified planner} & \textbf{Online interactions} \\
        \midrule
        LeWM~\citep{maes2026leworldmodel} & \xmark & \xmark & \xmark & \xmark \\
        \midrule
        Sub-JEPA~\citep{zhaoSubJEPASubspaceGaussian2026} & \xmark & \cmark & \xmark & \xmark \\
        SMWM~\citep{ivashkovSensorimotorWorldModels2026} & \xmark & \cmark & \xmark & \xmark \\
        \(\Sigma\)-LeWM~\citep{zuSLeWMLearningWorld2026} & \xmark & \cmark & \xmark & \xmark \\
        SALT~\citep{zhangOneStepAccuracyStateAffine2026} & \xmark & \cmark & \xmark & \xmark \\
        Fast-LeWM~\citep{gaoFastLeWorldModel2026} & \xmark & \cmark & \xmark & \xmark \\
        NGC~\citep{youLatentWorldModels2026} & \xmark & \xmark & \cmark & \xmark \\
        LeFlow~\citep{huangLeFlowGenerativeLatent2026} & \xmark & \xmark & \cmark & \xmark \\
        Fast-LeWM + SC~\citep{gaoFastLeWorldModel2026} & \xmark & \cmark & \cmark & \xmark \\
        PPWM~\citep{fengParallelPredictiveWorld2026} & \xmark & \cmark & \cmark & \xmark \\
        RC-aux~\citep{liPredictiveNotPlannable2026} & \xmark & \cmark & \cmark & \xmark \\
        IMWM~\citep{gaoIMWMIntuitionModels2026} & \cmark & \xmark & \cmark & \xmark \\
        LEAP~\citep{phamLatentEnergyAction2026} & \cmark & \xmark & \cmark & \xmark \\
        GC-IDM~\citep{nguyenLatentGeometrySearch2026} & \cmark & \xmark & \cmark & \xmark \\
        Fast-JEPA~\citep{zhangFastJEPAAdvancingSuccessLatency2026} & \cmark & \cmark & \cmark & \xmark \\
        INTACT~\citep{sunINTACTIsomorphicIntenttoAction2026} & \cmark & \cmark & \cmark & \xmark \\
        \midrule
        \rowcolor{oursblue!10}
        \textbf{Ours} & \xmark & \xmark & \xmark & \cmark \\
        \bottomrule
    \end{tabularx}
    \caption{\textbf{Most methods depart from the JEPA recipe.}
    \cmark\ marks departures from the JEPA recipe of LeWM.
    \emph{Annotated data}: training signal beyond standard offline trajectories, such as imitated expert actions or simulator state labels.
    \emph{Hand-designed losses}: losses, heads or architectural changes beyond JEPA's next-latent prediction with anti-collapse regularization.
    \emph{Modified planner}: a planner changed from its base formulation, through a different cost, a learned action proposal, or a policy replacing search altogether.
    \emph{Online interactions}: updates to the WM from interaction with the environment after pre-training.
    Like LeWM, \Ours~leaves data, objective and planner unchanged; it only adds online interaction, post-training the WM on its own planning performance.}
    \label{tab:related}
\end{table}

Our work explicitly targets planning with latent dynamics models, as in~\citet{sobalLearningRewardFreeOffline2025}.
A growing body of work diverges from the simple paradigm or (1) learning dynamics from offline data and (2) use a simple search algorithm for downstream decision making, and Table~\ref{tab:related} groups methods by changes to (1) the offline data used to learn dynamics, (2) training objectives, (3) or downstream planning.
Overall, most of these methods depart from the JEPA recipe~\citep{lecun2022path} in pursuit of downstream planning gains.
We argue these can prove adversarial to developing WMs better suited for downstream control, with gains not directly attributable to the underlying dynamics model but potentially to higher capacity planners.
For reproducibility, we include a \href{https://github.com/fracapuano/evolving-wm/blob/61254d259cade434bf32eccac2d97ca3daaef462/external/baselines.toml}{checkpoint registry}, listing both the baseline releases and revisions.
Lastly, We retrained RC-aux on PushT by adding a reachability head to the released LeWM backbone and training both on PushT expert trajectories (1,000 AdamW updates, batch size 128, peak learning rate $5\times10^{-5}$, reachability weight 0.35, seed 3072).  Table~\ref{tab:c5-checkpoints} links our four post-trained LeWM checkpoints.

\paragraph{Planning}

Episodes succeeds the first time it meets the task criterion within the control budget \( T \). 
Throughout, we report mean success (\%) and sample standard deviation across planning seeds 43--47.
Under the \texttt{low} budget, CEM planners sample 64 plans per iteration, keep 8 elites and run 3 iterations. 
Lastly, CEM planners return a single plan of up to 25 controls, to be executed downstream without replanning.
Under the \texttt{standard} budget, CEM samples 300 plans, keeps 30 elites and runs 10 iterations (30 on PushT, in keeping with~\citet{maes2026leworldmodel}). 
CEM returns a single plan of 25 controls, but allows for replanning (i.e., running another CEM search) once after 25 controls, for a total of up to 50 controls.
During search, pretrained LeWM checkpoints are used to predict the end-state \( z_\text{end}^{(i)}\) of a given action sequence \( \mathbf{a}_i\). 
Action sequences are typically used by the LeWM autoregressively: checkpoints start from an encoded observation \( z_0 \) and predict the next latent \(z_c\) after each block of \( c=5\) candidate actions, until \( \mathbf{a}_i \) is exhausted. 
Each predicted latent \( z_c\) then becomes input to the next autoregressive step.
CEM ranks plans by the squared distance \( \Vert z_g - z_\text{end} \Vert_2^2 \) from the predicted endpoint to the encoded goal.
Prior works, e.g. Fast-LeWM, change this and instead represents the 25 actions as one block, avoiding auto-regressive generation.
Despite \Ours~relying on autoregressive generation, we still retain each baseline's native action representation.

\section{Policy learning on top of LeWM}
\label{app:policy_exploits}

This experiment aims at demonstrating that external policy modules can learn to perform tasks despite poor WMs.
To this aim, we train a goal-conditioned policy with PPO~\citep{schulmanProximalPolicyOptimization2017a} on \envname{TwoRoom}, using a pretrained LeWM observation encoder in two settings.
In the first, only the actor and critic are updated, leaving the LeWM observation encoder frozen. 
In the second, policy gradients update both the policy and LeWM encoder. 
The actor and critic take concatenated embeddings of the current and goal images as input, have a shared 128-unit $\tanh$ MLP, and separate action-mean and value heads. 
During training, the actor samples from a diagonal Gaussian centered at the actor's output mean, followed by $\tanh$, and evaluation uses $\tanh$ of the mean.
Both runs use seed 0, 512 parallel environments and the TwoRoom pools detailed in Appendix~\ref{app:tasks}. 
Episodes end on success or after 25 controls. 
The reward is sparse, and equals the negative distance to the goal in pixels only upon episode completion.
During training, we normalize the episode return using the  running standard deviation of returns.
PPO uses a batch size of 256, clipping 0.2, discount 1, GAE parameter 0.95 and gradient-norm clipping at 0.5. 
We use Adam at $3\times10^{-4}$ for both the actor and critic. 
The frozen-encoder run uses two PPO epochs per update and the fine-tuned run uses four and updates the encoder at $10^{-5}$.

\section{Planning with an oracle WM}
\label{app:oracle_wm}

For Figure~\ref{fig:oracle}, both models use CEM planner to choose a single 25-control plan, which we execute in TwoRoom without replanning. 
The oracle rolls out each candidate action sequence in the simulator and ranks it by the straight-line distance in pixels from the agent's final position to the goal. 
LeWM ranks each sequence by the distance between its predicted final embedding and the embedding of the goal image. 
Circles mark where LeWM ends and triangles mark where the oracle ends.

Color shows how many candidate sequences CEM scores (candidates $\times$ iterations). 
We use $16\times1$, $32\times2$, $64\times3$, $128\times4$, and 300 candidates with 3, 6, 9 or 12 iterations. 
At each iteration, we keep the best $10\%$ of candidates, rounding up and keeping at least two.

\section{Start-goal pairs}
\label{app:tasks}

For the main evaluation we generate 10,000 training tasks, 1,000 validation tasks, and 1,000 held-out test tasks per environment, using seeds 3072, 15072, and 27072, respectively. 
Within each evaluation suite we reuse the same ordered pairs across checkpoints and planning seeds.
Notably, we do \textit{not} modify the success criteria used in~\citet{maes2026leworldmodel}.

\paragraph{TwoRoom:} We sample valid start and goal positions uniformly, but we filter samples so that selected pairs are between 50px and 70px away from each other in euclidean straight-line distance. 
Of these, we keep pairs with a doorway-aware path of at most 90 pixels. 
In the 50 released LeWM pairs, 13 task pairs start within 30 pixels of their goal, while our 1,000 evaluation pairs all start at least 50 pixels away.

\paragraph{PushT:}
We uniformly sample a valid starting position and orientation for the T-block, placing the pusher near a point sampled uniformly along its boundary.
We generate a 20-step steering trajectory, changing the target after 10 steps, and use the resulting terminal state as the goal.
To ensure that solving the task requires manipulating the block, we retain only pairs for which the block translates by at least 20 pixels or rotates by at least $20^\circ$.
We additionally require the gap between the pusher and the block's surface at the goal to be at most 5 pixels.

\paragraph{Reacher:}
We sample start and goal configurations uniformly in joint space within three equally represented groups.
In the first group, the wrist angle changes sign between the start and the goal.
In the remaining two groups, the wrist angle retains its sign, with either both wrist angles having magnitude at least 2 radians or at least one having magnitude below 2 radians.
We retain pairs where the fingertip positions are at least 4\,cm apart and the larger of the two absolute joint-angle changes is between 1 and 1.75 radians, accounting for the periodicity of the shoulder joint.
Starting from rest, we verify that a clipped PD controller with gains $k_p=8$ and $k_d=0.2$ can bring both joints within 0.04 radians of their goal angles in at most 20 control steps.

\paragraph{Cube:} We uniformly sample a goal position on the tabletop for the cube. 
We then choose a radius uniformly between 10 and 40\,cm and sample the cube's starting position uniformly inside a sphere of that radius around the goal. 
We keep pairs where the gripper can hold the cube at the start for 0.25 seconds and the whole cube is visible from the front camera at both the start and the goal.

\section{Reproducibility details}
\label{app:best_models}

\begin{figure}[t]
    \centering
    \includegraphics[width=\linewidth]{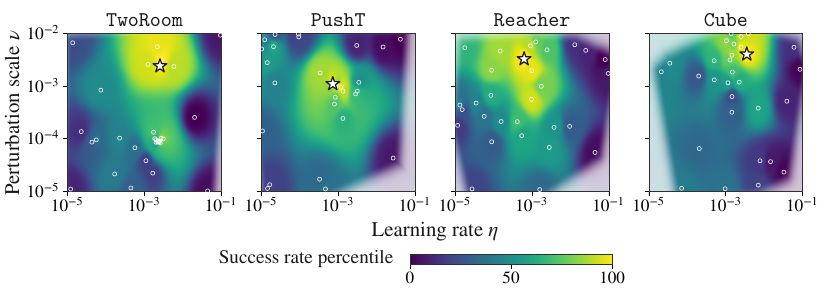}
    \caption{\textbf{Visualizing hyperparameter sweeps.}
    Circles mark the 30 trials per environment, sampled with Bayesian Optimization. 
    Colors show the validation success rate percentile within each environment.
    Stars mark the best values, reported as well in Table~\ref{tab:c5-checkpoints}.}
    \label{fig:hyperparameter-heatmaps}
\end{figure}

\paragraph{Hyperparameter sweeps:} For our method, we mainly tune learning rate \( \eta \) and perturbation scale \( \nu \) jointly, using 30 trials per environment.
We use Bayesian search for the highest success rate in Weights \& Biases with log-uniform ranges of $[10^{-5},10^{-1}]$ for the learning rate $\eta$ and $[10^{-5},10^{-2}]$ for the perturbation scale $\nu$ (Figure~\ref{fig:hyperparameter-heatmaps}), maximizing the success rate on \(\mathcal{Q}_{val}\), the validation pool of 1,000 tasks. All tables and comparisons against other baseline methods are done on 1,000 in-distribution but disjoint tasks \(\mathcal{Q}_{test}\).
Given validation tasks are generated from the same distribution as train ones, we find no difference in the rankings of candidate \( \eta, \nu \) between \( \mathcal Q_\text{train}\) and  \( \mathcal Q_\text{val}\).

\paragraph{Post-training LeWM:} 
Starting from the official LeWM pretrained weights for each environment (\texttt{quentinll/\allowbreak lewm-*}), we perturb the visual encoder, action encoder and predictor, including their trainable projections.
For each supported linear or convolutional layer, including the patch projection, we perturb its weight matrix and bias. 
Positional embeddings, normalization parameters and other unsupported tensors are fixed. 
Each update uses $P=1{,}024$ candidates organized into 512 mirrored pairs of rank $r=1$. 
We resample independent standard-normal factors $A_j,B_j$ for each matrix and update, and evaluate both signs of $E_j=A_jB_j^\top/\sqrt r$. 
One-dimensional parameters, e.g. biases, receive dense Gaussian noise. 
We draw one training task per pair ($Q=1$).
During training, CEM is seeded with seed 42.
For training speed, we evaluate candidate parameters in \texttt{bf16} precision, but perform updates in \texttt{fp32} precision.
Each candidate plans from three $224\times224$ frames, a CEM variance scale of one, and uses the \texttt{low} planning budget during training.
We score the executed plan based on fitness functions designed to give a continuous signal as the candidate nears success.
\envname{TwoRoom} uses negative Euclidean agent--goal distance in pixels and Cube uses negative Euclidean block--goal distance in meters, natively provided by the simulator. 
For \envname{PushT}, fitness is $-\max(d_T,d_p)$ in pixels, where $d_T$ is the root-mean-square Euclidean displacement of the exterior T-block vertices and $d_p$ is the pusher displacement.
For \envname{Reacher}, let $e_1,e_2$ be absolute shoulder and wrist errors, with the shoulder error wrapped modulo $2\pi$. 
For $\epsilon=0.05$ rad, we set $h^2=\sum_{i=1}^2\max(e_i-\epsilon,0)^2$, and fitness is $-h/(h+\epsilon)$.
WE use the same success thresholds \( \epsilon \) used in~\citet{maes2026leworldmodel}.

\paragraph{Fitness normalization and update details.} 
We score each perturbation pair at $W+\nu E_k$ and $W-\nu E_k$, and keep both $\nu$ and $\eta$ fixed within each run.
We standardize all $P$ fitness values before taking the difference within each pair.
We use no warmup, rank transform, momentum, weight decay or update clipping during updates, as in~\citet{sarkar2025evolution}.

\paragraph{Planning budgets.}
We do not tune the CEM planning budget during training, and during the standard sweep, each trial uses the \texttt{low} planning budget.
In the planner-budget ablation, we evaluate every budget listed in Appendix~\ref{app:training-planning-budget} and keep $\eta$ and $\nu$ fixed across budgets for each environment and training pool.

\begin{table}
\centering
\caption{Best checkpoint weights after 50{,}000 post-training updates. Learning rates and perturbation scales are rounded.}
\label{tab:c5-checkpoints}
\small
\setlength{\tabcolsep}{4pt}
\begin{tabular}{@{}llrr@{}}
\hline
\textbf{Environment} & \textbf{Weights file} & \textbf{Learning rate} $\eta$ & \textbf{Perturbation scale} $\nu$ \\ \hline
\envname{TwoRoom} & \href{https://huggingface.co/boldlab/lewm-post-trained-tworoom-c5/blob/2c8c071f1fcb5cbf4e17c2d7d76593b5ba8a7d7f/weights.pt}{\texttt{weights.pt}} & 0.002523 & 0.002439 \\
\envname{PushT}   & \href{https://huggingface.co/boldlab/lewm-post-trained-pusht-c5-new-tasks/blob/1456a5640139208c75689c852906a45b90bff6aa/weights.pt}{\texttt{weights.pt}} & 0.0007184 & 0.001114 \\
\envname{Reacher} & \href{https://huggingface.co/boldlab/lewm-post-trained-reacher-c5-old-lr-sigma-new-reacher-tasks/blob/main/weights.pt}{\texttt{weights.pt}} & 0.0006199 & 0.003310 \\
\envname{Cube}    & \href{https://huggingface.co/boldlab/lewm-post-trained-cube-c5/blob/0723224abcb7eb9cb10e36b765a435ee061d7442/weights.pt}{\texttt{weights.pt}} & 0.003507 & 0.004080 \\
\hline
\end{tabular}
\end{table}

\section{LeWM Legacy Tasks}
\label{app:lewm-tasks}

On the tasks released with LeWM, post-training raises average success from 43.9\% to 46.6\% under the \texttt{low} budget (Table~\ref{tab:lewm-tasks-low-planner}).
Success improves in \envname{TwoRoom} (+8.4) and \envname{PushT} (+6.8), decreases in \envname{Reacher} ($-$4.8), and remains approximately unchanged in \envname{Cube} (+0.4).
Under the \texttt{standard} budget (Table~\ref{tab:lewm-tasks-standard-plan}), average success rises from 82.5\% to 84.2\%, with improvements in \envname{TwoRoom} (+8.4) and \envname{Reacher} (+8.8), and decreases in \envname{PushT} ($-$2.4) and \envname{Cube} ($-$8.0).
We note, however, that the released tasks are limited in both number and difficulty: with only 50 tasks per environment, a single task accounts for 2 percentage points, so most of these differences fall within noise, and a planner with random elites solves nearly half of the \envname{Cube} tasks.
Trivial tasks prove particularly adversarial to our method, as updates to the base model are computed from weights perturbations alone.
Thus, perturbations that result in similar outcomes due to the underlying nature of task prove particularly difficult for our method to learn from.
These tasks also differ in structure and number from those \Ours~is post-trained on, which may further contribute to the drops above.

\input{tables/04_lewm_tasks_standard_plan}

\input{tables/05_lewm_tasks_low_plan}

\section{Online World-Modeling baselines}
\label{app:online-baselines}

We compare three ways to update pretrained LeWM from online rollouts, without using an explicit separate policy. 
Each method receives 5,000 rounds of 1,024 rollouts with 25 controls each. 
For \Ours{}, we use the first 5,000 updates of the C5 runs in Table~\ref{tab:c5-checkpoints}, keeping the learning rate and perturbation scale from the full runs.
OWM and Filtered-OWM collect trajectories under the same \texttt{low}-budget planner as in \Ours. 
Both train on five-action clips from the current round, using mean squared error to predict the latent five controls ahead and a SIGReg weight \( \lambda = 0.09 \)~\citep{maes2026leworldmodel}. 
\texttt{OWM} samples trajectories to update the base LeWM checkpoint using all eligible clips. 
\texttt{Filtered-OWM} (\texttt{F-OWM}, for short) samples only the rollouts with the smallest terminal distance. 
Both take 100 AdamW steps per round with a global batch size of 128, weight decay of $10^{-3}$ and gradient norm clipping at 1. 
Full \texttt{OWM} and \texttt{Filtered-OWM} update the whole model, while the encoder-only and predictor-only variants update the pixel encoder and dynamics predictor separately.
We search hyperparameters such as the the learning rate \( \eta \), budgeting the same 30 Bayesian trials per baseline variant and environment, same as \Ours.
For all \texttt{OWM} variants, we sweep only the learning rate, sampled log-uniformly from $8\times10^{-6}$ to $3\times10^{-4}$. 
\texttt{REINFORCE} uses the same range and also varies the number of rollouts per start--goal pair (8, 16 or 32), with collection temperature fixed at $\tau=0.05$. 
We standardize negative terminal distance within each group and sum the log probabilities of the sampled elite order over the three CEM iterations. 
We hold the sampled actions and Gaussian refits fixed when computing the gradient. 
\texttt{REINFORCE} takes one AdamW step per round with weight decay of 0.01 and no gradient clipping.

\begin{figure*}[t]
  \centering
  \includegraphics[width=0.8\linewidth]{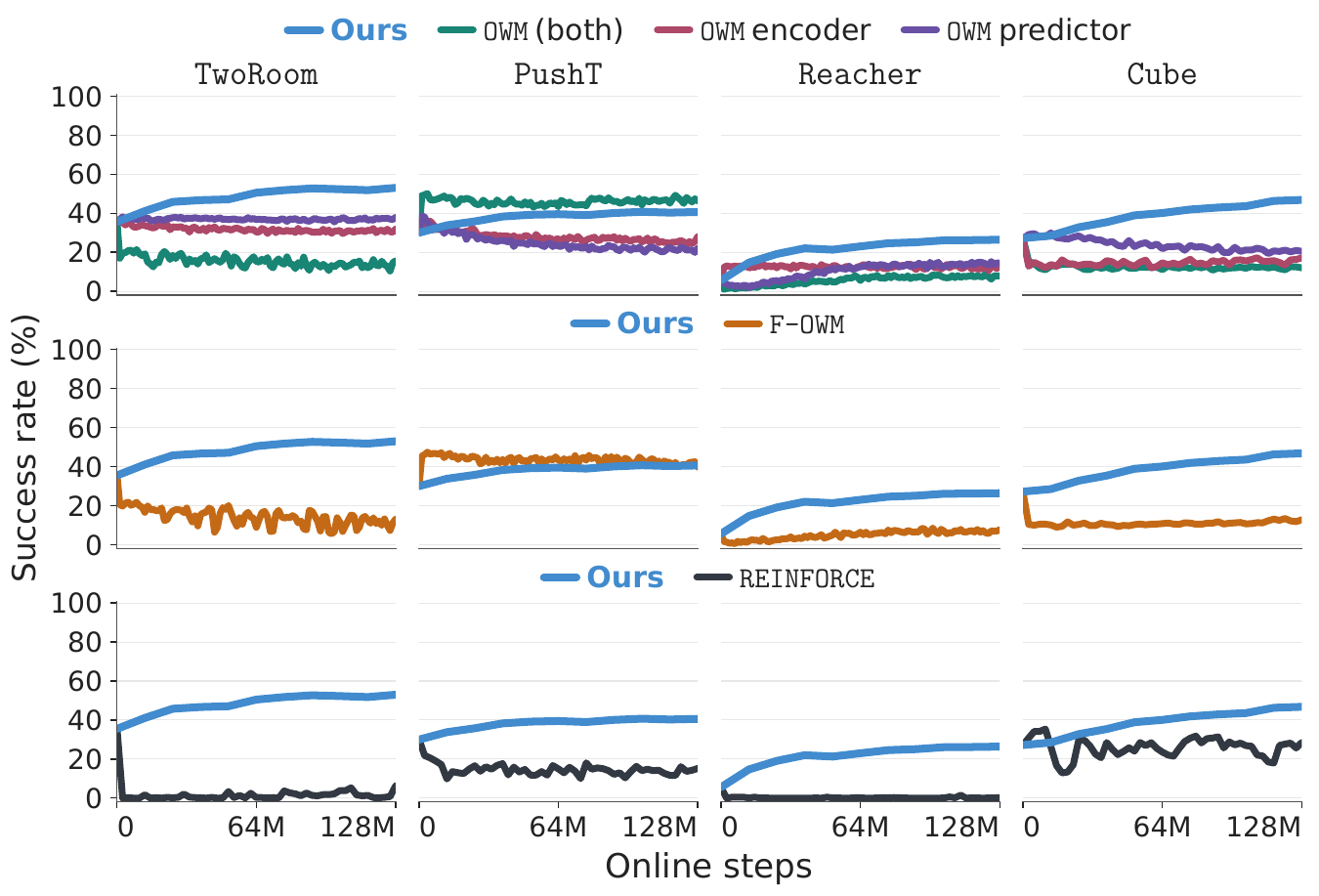}
  \caption{\textbf{Online world modeling.} 
  The top row compares \Ours{} with three \texttt{OWM} variants that update both the encoder and predictor, the encoder and its projector only, or the predictor only. The middle row compares \Ours{} with \texttt{F-OWM} (filtered online world modeling), and the bottom row compares it with \texttt{REINFORCE} at $\tau=0.05$. Each baseline curve shows the completed trial with the highest validation success at 128M online environment steps in its sweep and environment, compared to the best run of \Ours.}
  \label{fig:online-baselines-appendix}
\end{figure*}

\section{Planning efficiency with replanning}
\label{app:eval_planning_budget}
\begin{figure}[h]
    \centering
    \includegraphics[width=\linewidth]{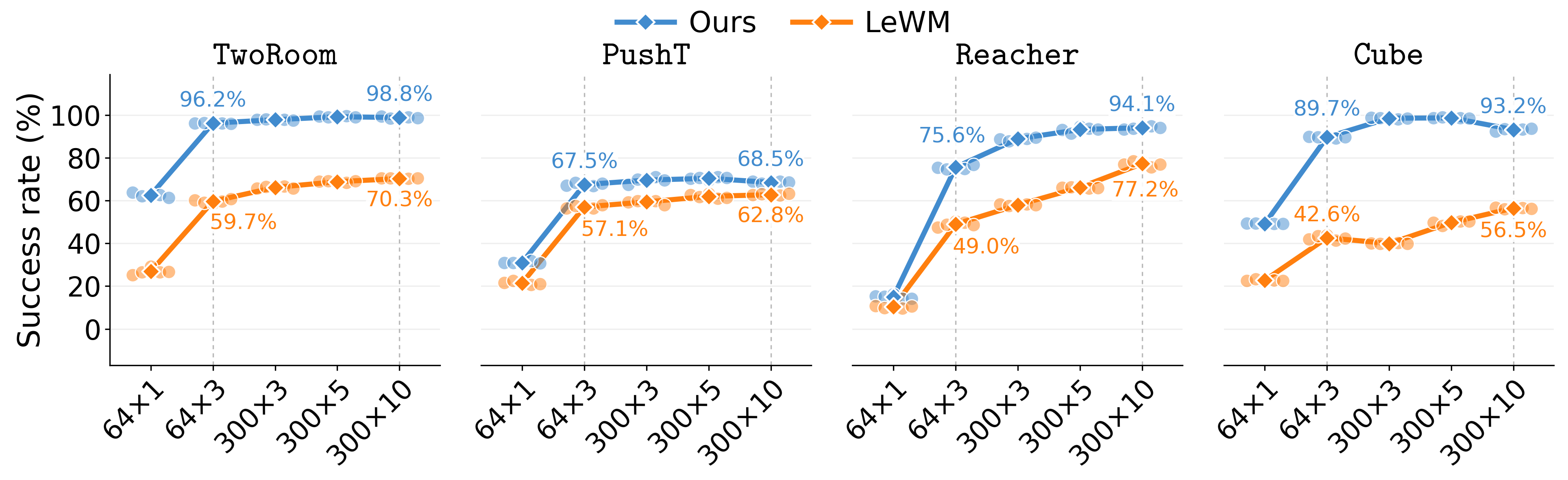}
    \caption{\textbf{Success rate as a function of the planning budget, with one replan (50 controls).}
    Using 93.6\% fewer candidate evaluations per planner call, \Ours~at \(64 \times 3\) achieves higher mean success than LeWM at \(300 \times 10\) in three of four environments (\envname{TwoRoom}, \envname{PushT}, and \envname{Cube}).}
    \label{fig:pareto-50}
\end{figure}

Figures~\ref{fig:pareto-25-controls} and~\ref{fig:pareto-50} compare base and post-trained LeWM at five CEM budgets: $64\times1$, $64\times3$, $300\times3$, $300\times5$ and $300\times10$, where each setting gives the number of candidate plans per iteration and the number of iterations. 
Points show individual planning seeds and diamonds show their mean.
In Figure~\ref{fig:pareto-25-controls}, the model plans once and executes up to 25 controls. 
In Figure~\ref{fig:pareto-50}, if the goal has not been reached after 25 controls, we take a new observation and run CEM again. 
This lets the model plan its next 25 controls from where it actually ended up and correct for errors in the first plan.
At $64\times3$ per planner call, both models solve more tasks in all four environments when allowed this second plan, indicating the relevance of replanning.

\section{Ablations}
\label{app:ablations}

\subsection{Training JEPA WMs for control end-to-end}
\label{app:fixed-components}

We now provide more details about our experiments on training WMs for control end-to-end.
For simplicity, we present our negative results on this attempt in the \envname{TwoRoom} environment only (Figure~\ref{fig:end-to-end}).
In the joint-training condition, both the visual encoder and latent dynamics predictor are initialized from scratch as in Section~\ref{app:end-to-end} and trained jointly exclusively with control signal.
In the fixed-predictor condition, CEM starts each candidate sequence from the task's simulator snapshot, executes the sequence through its true dynamics, and renders its terminal image.
The trainable encoder embeds this image and the goal image, and CEM minimizes the squared distance between their embeddings through the learned encoder.
Alternatively, we learn can fix the encoder and learn the dynamics predictor from scratch. 
The position encoder directly accesses the agent’s ground-truth coordinates from the simulator state, normalizing each coordinate to $[-1,1]$ range. 
Then, we broadcast its normalized \( x\) and \( y \) values to $(x,-x,y,-y,1,-1)$, forming a 192-dimensional embedding and uses an identity projector. 
We then learn the same predictor as in LeWM.
All three conditions use the same 10,000 training tasks, 1,000 validation tasks, 10,000 post-training updates, a population of 1,024 with mirrored rank-one perturbations, and one task per perturbation. 
Each planner uses the \texttt{low} budget with base CEM seed 42. 
We use the standard hyperparameter optimization method detailed in Section~\ref{app:best_models}.

\subsubsection{Training LeWM for control end-to-end.}
\label{app:end-to-end}
In this experiment, for each of the four environments, we skip LeJEPA pretraining altogether, and train both encoder and predictor for control, from scratch. 
We use the same \texttt{low} planner and ES update as in our post-training experiments. 
Thus, these models are trained using exclusively planning performance as fitness.
Notably, in this experiment, we use no latent-prediction or SIGReg loss.
We initialized the weights with a truncated normal distribution (standard deviation $0.02$), removed the biases, and trained the positional embeddings. 
Each update used 8,192 candidates across four GPUs, using mirrored pairs as in post-training.

We searched learning rates $\eta$ from $0.001$ to $0.3$ and perturbation scales $\nu$ from $0.001$ to $0.005$, keeping both fixed within each trial.
We budgeted 16 trials per environment, with up to four running at once and up to 50,000 updates per trial, and measured success rate on \( \mathcal Q_\text{val}\) every 1,000 updates.
Starting at 10,000 updates, we pruned trials whose best success rate had gained less than 0.5\% over the last 10,000 updates, or if it was on track to finish more than three points below the leader's score at that stage.

\subsection{Training planner budget}
\label{app:training-planning-budget}

\begin{figure}
    \centering
    \includegraphics[width=\linewidth]{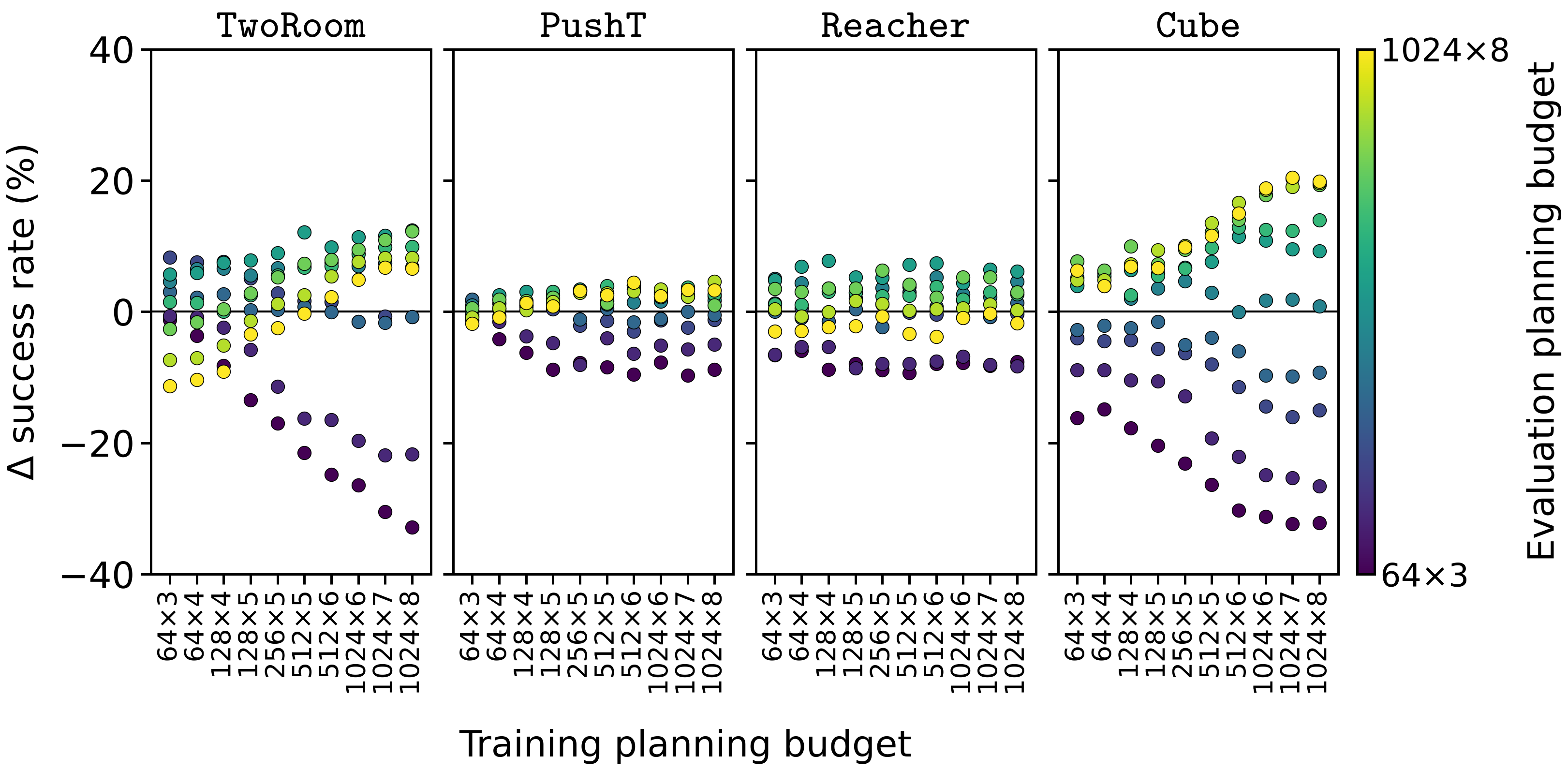}
    \caption{\textbf{Sensitivity to the evaluation planning budget by environment.} Each point shows how many percentage points a checkpoint's success rate at one evaluation budget lies above or below its mean across all ten \textit{evaluation} budgets.}
    \label{fig:planning-budget-per-env}
\end{figure}

We also explore varying the number of CEM samples and iterations used to score each candidate world model during post-training.
The ten settings, written as \texttt{samples} $\times$ \texttt{iterations}, were $64\times3$, $64\times4$, $128\times4$, $128\times5$, $256\times5$, $512\times5$, $512\times6$, $1024\times6$, $1024\times7$ and $1024\times8$. 
Each used eight elites and a 25-control horizon, and we do not sweep the number of elites. 
We trained a single model up to 10,000 post-training updates per setting, on each of the four environments, separately on our 10,000-task training pool.
We held the initial checkpoint, learning rate, perturbation scale, action normalization and task sampler fixed across planner budgets within each environment and training pool, re-using the best hyperparameters for the released checkpoint outlined in Table~\ref{tab:c5-checkpoints}. 
We evaluated each final checkpoint at all ten planning budgets and report the results separately for each environment in Figure~\ref{fig:planning-budget-per-env}.

\subsection{Post-training seed}

To make sure the hyperparameters selected by our sweeps are not specific to the original post-training seed (3072), we repeat post-training with two additional seeds (103072 and 203072).
We keep all hyperparameters fixed, including the learning rate $\eta$ and perturbation scale $\nu$, and find no significant discrepancy in the terminal success rate across different runs with different seeds.




\subsection{Scaling population size}
\label{app:pop_scaling}

We post-trained the same pretrained LeWM on \envname{TwoRoom} with nine population sizes, doubling $P$ from 512 to 131,072. 
Each population size uses one training seed. 
We then used the same learning rate $\eta=0.05$ and perturbation scale $\nu=0.01$. 
Each mirrored pair shared one task sampled from the 10,000-task training pool. 
We use \texttt{bf16} precision for the updates, the \texttt{low}-budget planner, and seed 42 for periodic evaluations.
We maintain a ceiling of \( P = 8192 \) candidates per GPU, and scale population by upscaling compute.
The interaction axis in Figure~\ref{fig:scaling} counts $25P$ budgeted online controls per update.

\Needspace{4\baselineskip}
\subsection{Action chunking}

\paragraph{Pre-training with larger action chunks}

Throughout, we always used the released weights for LeWM.
However, we also explored re-training a base LeWM with a larger action chunk (\(c=25\)), mostly to speed up our method and avoid autoregressive dynamics prediction.
In this, we train \textit{C25} models, which take an history of frames, and predict the end-state latent of an entire action plan using all 25 actions used for a planner, at once.
Both our C25 and the legacy \textit{C5} models use a 90:10 split for validation. 
C5 splits windows at random and C25 splits whole episodes.
C25 follows the same 100-epoch schedule as C5, then trains
for 50 more epochs at fixed learning rate $5\times10^{-6}$.
This is necessary as training with larger action chunks results in higher terminal loss, which in turn justifies training for longer.

\paragraph{Post-training}
Both C5 and C25 models plan using sequences of 25 actions.
However, C5 scores each plan using five auto-regressive predictor calls, while C25 uses one only. 
We use the same CEM budgets, post-training update and task scores for both models (Appendix~\ref{app:best_models}). 
We tune the learning rate and perturbation scale separately for each chunk size. 
We release our best C25 checkpoints \href{https://huggingface.co/collections/boldlab/c25-post-trained-6b0761fc03e80bdd0bdb0183}{here}, and present the corresponding results in Table~\ref{tab:action-chunking}.

\input{tables/06_our_tasks_action_chunking}



\section{Results on \texttt{stable-envs}}
\label{app:stable-envs}

\subsection{Training and evaluation}

\paragraph{Pretraining data.}
We collect 474,935 trajectories (80.5M controls over 119.6M simulator steps) using a mix of goal-directed and exploratory policies (Table~\ref{tab:stable-envs}).
In practice, we hold each action for $R$ simulator steps during data collection, post-training and evaluation.
We use $R=2$ for \envname{CartPole}, \envname{DMC Swimmer}, \envname{SimplePointMaze}, \envname{TwoRoom} and \envname{TwoRoomTarget}, $R=3$ for both \envname{MountainCar} variants and all eight \envname{OGBench PointMaze} variants, $R=5$ for \envname{DMC PointMassEasy} and $R=10$ for \envname{DMC CartpoleSwingup}. Elsewhere, $R=1$.
We train LeWM on the RGB images and the pre-recorded actions alone.

\begin{table}[htbp]
\centering
\caption{\textbf{Tasks by family.} We give examples of pretraining trajectories and physical errors. The last column counts environments where post-training with \Ours~resulted in higher validation success rates.}
\label{tab:stable-envs}
\small
\setlength{\tabcolsep}{3pt}
\renewcommand{\arraystretch}{1.10}
\begin{tabularx}{\linewidth}{@{}l>{\raggedright\arraybackslash}X>{\raggedright\arraybackslash}Xr@{}}
\toprule
\textbf{Family} & \textbf{Pretraining trajectories} & \textbf{Physical error} & \textbf{Improvements} \\
\midrule
Navigation & Detours, drift correction & Distance to goal & \textcolor{oursblue}{4}/5 \\
OGBench & Maze traversal, grasping & Agent or object distance to goal & \textcolor{oursblue}{22}/27 \\
DM Control & Reaching, swing-ups, walking & Target distance or joint error & \textcolor{oursblue}{15}/17 \\
Fetch & Reaching, pushing, grasping & Goal and contact distances & \textcolor{oursblue}{7}/12 \\
Classic control & Balancing, braking & Pose or stopping error & \textcolor{oursblue}{3}/5 \\
Craftax & Exploration, harvesting & Grid distance, steps to harvest & \textcolor{oursblue}{3}/4 \\
PushT & Pushes with action noise & Max. normalized pose error & \textcolor{oursblue}{1}/2 \\
Roadster & Steering, braking, recovery & 3D distance to waypoint & \textcolor{oursblue}{4}/5 \\
MiniWorld & Avoiding moving blocks & Distance to goal cell & \textcolor{oursblue}{1}/1 \\
MS-Human & Perturbed gaits, recovery & Error across six joint angles & \textcolor{oursblue}{1}/1 \\
PyFlyt & Climbing, hovering, landing & Angle to target rocket axis & \textcolor{oursblue}{1}/1 \\
\bottomrule
\end{tabularx}
\end{table}

\paragraph{JEPA pretraining.}
We pretrain LeWM~\citep{maes2026leworldmodel} from scratch on each separate dataset. 
Each prediction spans $5R$ simulator steps.
We split the data 90:10 by episode, keeping trajectories that branch from the same state together.
We use AdamW with batch size 128, weight decay $10^{-3}$ and gradient clipping at norm one.
For \sigreg{}, we use a weight of 0.09, 1,024 projections and 17 knots, as in~\citep{maes2026leworldmodel}.
We sweep only the peak learning rate for LeWM pretraining ($10^{-5}$, $5\times10^{-5}$ or $10^{-4}$), and train for 100 epochs following~\citet{maes2026leworldmodel} using 1\% linear warmup and cosine decay.
We select the checkpoint with the lowest JEPA validation loss across learning rates and epochs $10,20,\ldots,80$.

\paragraph{Post-training.}
We use the negative physical error of the executed plan as the fitness score for \Ours~(Table~\ref{tab:stable-envs}).
Appendix~\ref{app:stable-envs-tasks} describes the start--goal pairs.
In 47 environments, reaching the goal at any simulator step counts as success, including during a repeated action.
We use the smallest error reached, except in OGBench manipulation, where we score the state at success or timeout.
In the other 33, we require success at the endpoint and generally use the final error.
In each of the four original sweeps, we select the hyperparameter \(\eta, \nu \) setting based on validation success at 50,000 updates on the 1,000 \texttt{large} validation tasks.
Averaging these settings across the four canonical LeWM environments gives $\eta=0.001969$ and $\nu=0.002713$.
We then use these averaged hyperparameters, and the same population, normalization, perturbations' rank settings as in \Ours.
Each mirrored pair shares the same CEM noise. 
Across the 80 environments, the mean and median gains in success are 5.09 and 0.45 percentage points under the \texttt{low} budget, respectively, and 4.52 and 0.50 percentage points under the \texttt{standard} budget.
Thus, success improves in 62 and 52 environments, respectively.

\subsection{Start--goal pairs}
\label{app:stable-envs-tasks}
We sample 10,000 training and 1,000 validation pairs per environment.
Where uniform sampling would otherwise favor a single type of task, we stratify the pairs by distance, route or type of interaction.
For example, in \envname{TwoRoom}, uniformly sampling start and goal positions can give us too many pairs where the agent can move straight to the goal, so we explicitly control the proportion of pairs that require a detour through the doorway.
We only keep pairs where we verify that the goal can be reached in the simulator within 19 controls.
The planner only sees the start and goal images.
Task pairs are sampled as follows:

\begin{itemize}
\item \textbf{Navigation.}
We sample valid positions at least 50 pixels apart in the \envname{TwoRoom} and \envname{Piecewise} variants and at least two units apart in \envname{SimplePointMaze}.
A waypoint controller verifies each route. In each case, 25\% of routes are direct. The rest require a detour in \envname{TwoRoom}, \envname{TwoRoomTarget} and \envname{SimplePointMaze}, or a correction for drift in \envname{Piecewise} and \envname{PiecewiseZones}.

\item \textbf{OGBench mazes.}
We sample pairs of free positions and check reachability.
In \envname{PointMaze}, 50\% of pairs require a detour, 25\% a turn or a portal and 25\% allow a direct path.
In \envname{AntMaze}, we sample roughly 25\% nearby, 25\% intermediate and 50\% harder goals, including corners.
In \envname{HumanoidMaze}, we sample goals from short walks, with about 5\% around corners.

\item \textbf{OGBench manipulation.}
In \envname{OGBCube}, we sample equal numbers of lifts and placements, with cube positions at least 8\,cm apart. The cube must come within 4\,cm of its goal.
In \envname{OGBScene}, we sample seven types of tasks roughly equally. These involve moving the cube, drawer or window, pressing either button, or unlocking and moving the drawer or window. All target states must match.

\item \textbf{DM Control.}
For reaching, balancing, swing-up and catching, we sample valid poses and velocities and use the task target or one reached in a short rollout. In \envname{Swimmer}, we keep targets more than 20\,cm from the path the swimmer follows without acting.
In the five locomotion tasks, we sample poses from the same trajectory that differ by more than $20^\circ$ in at least one leg joint. All selected joints must come within $10^\circ$ of their goals.

\item \textbf{Fetch.}
We vary gripper, object and goal positions and reject pairs solved by passive motion.
In \envname{FetchReach}, the gripper starts at least 18\,cm from the goal. In the other tasks, the object starts at least 10\,cm away. The gripper or object must finish within 5\,cm of the goal.

\item \textbf{Classic control.}
We sample positions, angles and velocities and filter out pairs solved by the constant actions we test.
The agent must balance the pole at a target cart position, match a pendulum angle or reach a raised \envname{Acrobot} pose.
In both \envname{MountainCar} variants, the car starts at rest and must stop at a position at least 0.16 units away.

\item \textbf{Craftax.}
We sample a walkable starting tile and a reachable goal at least three grid steps apart in a newly generated world.
Roughly two thirds of tasks require reaching a tile and the rest require harvesting a specific tree and gaining wood. The agent must finish alive on the correct floor.

\item \textbf{PushT.}
We start the pusher and block at rest. A short sequence of pushes gives us the goal positions and block angle.
We reject pairs solved by moving straight to the pusher's goal or leaving the block in place. Both variants use the success thresholds in Appendix~\ref{app:tasks}.

\item \textbf{Roadster.}
We sample a state from a driving trajectory and take the 3D position reached after a short rollout as the goal.
We reject waypoints within 1.4\,m of the start or reached by coasting or holding a fixed action. The chassis must come within 0.7\,m of the waypoint.

\item \textbf{MiniWorld.}
We sample two cells uniformly and vary the heading and block positions. We keep pairs at least six Manhattan steps apart. The agent must occupy the goal cell at control 25.

\item \textbf{MS-Human.}
We vary muscle activations from a recorded state to obtain a goal pose.
We keep pairs at least $6^\circ$ apart in Euclidean distance across the six hip, knee and ankle angles, excluding goals reached passively. Success requires an error of at most $3^\circ$.

\item \textbf{PyFlyt.}
We start from a sampled flight state and use the rocket's tilt after a short rollout as the goal. We require a change of more than $9^\circ$ and reject goals reached by coasting or the random controls we test. The rocket's up axis must come within $3^\circ$ of the target direction.
\end{itemize}

\section{Beyond LeWM}
\label{app:beyond-lewm}

Table~\ref{tab:beyond-lewm} compares DINO-WM and NanoWM before and after post-training under the \texttt{low} and \texttt{standard} planning budgets.

\paragraph{DINO-WM}
For DINO-WM~\citep{zhouDINOWMWorldModels2025} on \envname{TwoRoom}, \envname{PushT} and \envname{Cube}, we initialized the dynamics model from released PreJEPA weights (\texttt{HazelNam/}\allowbreak\texttt{anygoal}, \texttt{b27f9dac}).
These weights were trained on the \envname{TwoRoom}, expert \envname{PushT}, and single-cube expert datasets, respectively. 
The model encodes a $196\times196$ image into 196 spatial tokens with a frozen DINOv2-small encoder. 
The predictor uses three context frames and five controls per transition. 
For \envname{Reacher}, there were no PreJEPA released weights, so we pretrained the predictor and action encoder on the same \envname{Reacher} trajectories used to train LeWM. 
We minimized mean squared error on next-frame visual features for 100,000 optimizer updates, using AdamW, learning rate $5\times10^{-4}$, zero weight decay, effective batch size 32, gradient norm clipping at one, \texttt{bf16} mixed precision.

\paragraph{NanoWM}
Following NanoWM~\citep{huangNanoWorldModels2026}, we pretrained a separate 18M-parameter diffusion transformer on each environment's LeWM trajectories. 
The model encodes $64\times64$ RGB frames with a frozen \texttt{sd-vae-ft-mse} autoencoder. 
The transformer modules uses 12 layers of width 256, four attention heads and $2\times2$ latent patches. 
Each clip contains four frames spaced five controls apart. 
We sampled a diffusion timestep per frame from a standard logit-normal distribution, and used 1,000 diffusion steps, a squared-cosine schedule with zero terminal SNR, velocity prediction, and SNR weighting with $\gamma=5$. 
We trained the action-conditioned backbone for 100,000 updates with AdamW, learning rate $10^{-4}$, weight decay 0.01, batch size 64, and \texttt{bf16} mixed precision.

\paragraph{Post-training and evaluation}
We applied our method on the DINO-WM predictor and action encoder, and the NanoWM diffusion backbone. 
NanoWM runs the CEM planner in the frozen autoencoder latent space, encodes goal images, and uses two DDIM steps to predict dynamics. 
Both architectures used $P=1024$ for post-training update, and hyperparameter sweeps as detailed in Section~\ref{app:best_models}.
We used the same fitnesses, \texttt{low} planner budget as the LeWM models, and trained and evaluated DINO-WM and NanoWM on our training and test task sets. 
We release checkpoints for these in Table~\ref{tab:dino-nano-checkpoints}.

\begin{table}[htbp]
\centering
\caption{\textbf{DINO-WM and NanoWM checkpoints.} For each environment, links to the pre-trained and post-trained checkpoints, and the learning rate $\eta$ and perturbation scale $\nu$ used for post-training.}
\label{tab:dino-nano-checkpoints}
\small
\setlength{\tabcolsep}{4pt}
\begin{tabular}{@{}lrrrr@{}}
\hline
\textbf{Environment} & \textbf{Base Model} & \textbf{Post-trained} & \textbf{Learning rate} $\eta$ & \textbf{Perturbation scale} $\nu$ \\ \hline
\multicolumn{5}{@{}l}{\textit{DINO-WM}} \\
\envname{TwoRoom} & \href{https://huggingface.co/boldlab/evolving-dinowm-tworoom/blob/25fe03b53bf0aef242eb72dc36ac379968227d20/base/checkpoint.pt}{\underline{\texttt{weights.pt}}} & \href{https://huggingface.co/boldlab/evolving-dinowm-tworoom/blob/25fe03b53bf0aef242eb72dc36ac379968227d20/finetuned/weights_step_10000.pt}{\underline{\texttt{weights.pt}}} & 0.01445 & 0.009596 \\
\envname{PushT} & \href{https://huggingface.co/boldlab/evolving-dinowm-pusht/blob/29388c53e4bedf4e54784938b39a2535f182d0eb/base/checkpoint.pt}{\underline{\texttt{weights.pt}}} & \href{https://huggingface.co/boldlab/lewm-post-trained-pusht-dinowm-new-tasks/blob/cfef901c6c4e9709e8b655150f99051893d76539/weights.pt}{\underline{\texttt{weights.pt}}} & 0.04377 & 0.008351 \\
\envname{Reacher} & \href{https://huggingface.co/boldlab/evolving-dinowm-reacher/blob/50626c454e02fc72068fb508afc16ec41859b58f/base/checkpoint.pt}{\underline{\texttt{weights.pt}}} & \href{https://huggingface.co/boldlab/lewm-post-trained-reacher-dinowm-new-tasks/blob/b0a029f46d62c943bc89ab58c68dd1012168a6ec/weights.pt}{\underline{\texttt{weights.pt}}} & 0.01569 & 0.003154 \\
\envname{Cube} & \href{https://huggingface.co/boldlab/evolving-dinowm-cube/blob/1dd27dbc66a49a2f5fc368840018a7bc0dd8861e/base/checkpoint.pt}{\underline{\texttt{weights.pt}}} & \href{https://huggingface.co/boldlab/evolving-dinowm-cube/blob/1dd27dbc66a49a2f5fc368840018a7bc0dd8861e/finetuned/weights_step_10000.pt}{\underline{\texttt{weights.pt}}} & 0.02235 & 0.001744 \\
\hline
\multicolumn{5}{@{}l}{\textit{NanoWM}} \\
\envname{TwoRoom} & \href{https://huggingface.co/boldlab/evolving-nanowm-tworoom/blob/592ef45a31edbed4304321f02ba41958d1ca0610/base/checkpoint.pt}{\underline{\texttt{weights.pt}}} & \href{https://huggingface.co/boldlab/evolving-nanowm-tworoom/blob/592ef45a31edbed4304321f02ba41958d1ca0610/finetuned/weights_step_10000.pt}{\underline{\texttt{weights.pt}}} & 0.0002 & 0.005104 \\
\envname{PushT} & \href{https://huggingface.co/boldlab/evolving-nanowm-pusht/blob/aa6b40a968fd3e86e7b46ed965f5d18d38ea71ec/base/checkpoint.pt}{\underline{\texttt{weights.pt}}} & \href{https://huggingface.co/boldlab/lewm-post-trained-pusht-nanowm-new-tasks/blob/68c1931be1fa637fcc86497827a78687bcff77d4/weights.pt}{\underline{\texttt{weights.pt}}} & 0.007667 & 0.009384 \\
\envname{Reacher} & \href{https://huggingface.co/boldlab/evolving-nanowm-reacher/blob/8f385872a0d4a6742277348a3ffd749d3befc7ca/base/checkpoint.pt}{\underline{\texttt{weights.pt}}} & \href{https://huggingface.co/boldlab/lewm-post-trained-reacher-nanowm-new-tasks/blob/63ba4caf2c923a77a556ee3f726df1fa1a426168/weights.pt}{\underline{\texttt{weights.pt}}} & 0.004922 & 0.00001572 \\
\envname{Cube} & \href{https://huggingface.co/boldlab/evolving-nanowm-cube/blob/08762850705b58051d3b77ad33c41e5ba68b9828/base/checkpoint.pt}{\underline{\texttt{weights.pt}}} & \href{https://huggingface.co/boldlab/evolving-nanowm-cube/blob/08762850705b58051d3b77ad33c41e5ba68b9828/finetuned/weights_step_10000.pt}{\underline{\texttt{weights.pt}}} & 0.01772 & 0.005416 \\
\hline
\end{tabular}
\end{table}

\Needspace{22\baselineskip}
\section{Beyond Weight-space ES}
\label{app:dust}

\begin{wrapfigure}{r}{0.45\linewidth}
    \centering
    \includegraphics[width=\linewidth]{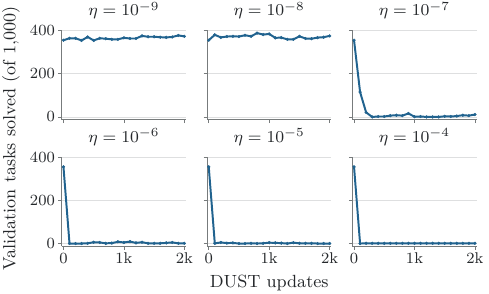}
    \caption{\textbf{DUST is unstable on \envname{TwoRoom}}. Each panel shows one learning rate, and the \texttt{low}-budget planner validation success rate every 100 updates.}
    \label{fig:dust-tworoom}
\end{wrapfigure}

To extend our method to other zeroth-order optimization algorithms, we tested DUST~\citep{dahal2026backprop} on \envname{TwoRoom} using one terminal score per executed plan.
DUST perturbs activations in groups and uses each candidate's score relative to its group mean to update the weights. 
Each update used 87 groups and 9,772 one-sided candidates, all evaluated on the same four tasks sampled from a training pool of 10,000. 
The global and local noise scales were 0.05 and 0.005. 
We tested six learning rates from $10^{-9}$ to $10^{-4}$ in factors of ten, using the same training seed.
We evaluated all runs on the same 1,000 held-out tasks used by \Ours~(Appendix~\ref{app:tasks}).
All runs solved 355/1000 tasks at initialization, and success fluctuated at the two smallest learning rates. 
By update 2,000, the run with $\eta=10^{-9}$ solved 373 tasks and the run with $\eta=10^{-8}$ solved 375. 
At higher learning rates, success fell to at most 21 tasks by update 200 and stayed that low (Figure~\ref{fig:dust-tworoom}).

We suspect this instability to be due to the inherently sparse credit assignment of goal-reaching behaviors: having solely access to a single terminal score can make it hard to tell which perturbations helped. 
Developed for language modeling, DUST can use feedback from the probability assigned to individual tokens.
In planning, instead, the entire rollout is scored with one single value---\(r_T \)---which may make the updates noisy and unstable.
In turn, this can provide an initial explanation of why larger learning rates proved unstable, collapsing performance early on.

\section{Visualizing rollouts}
\label{app:rollouts}

For each environment, we selected 20 paired tasks from the 1,000-task validation suite. 
We evaluated base LeWM and our checkpoints through a shared evaluation API, and visualize rollouts in the following panels. 
Each figure shows the shared start \(s_0\), the LeWM endpoint, and our endpoint, with the goal \(s_g\), and the executed paths in orange are for LeWM, and blue are for \Ours. 
Checkmarks and crosses indicate success and failure under the evaluator's task criterion.

\begin{figure}
    \centering
    \includegraphics[width=0.8\linewidth,height=0.91\textheight,keepaspectratio]{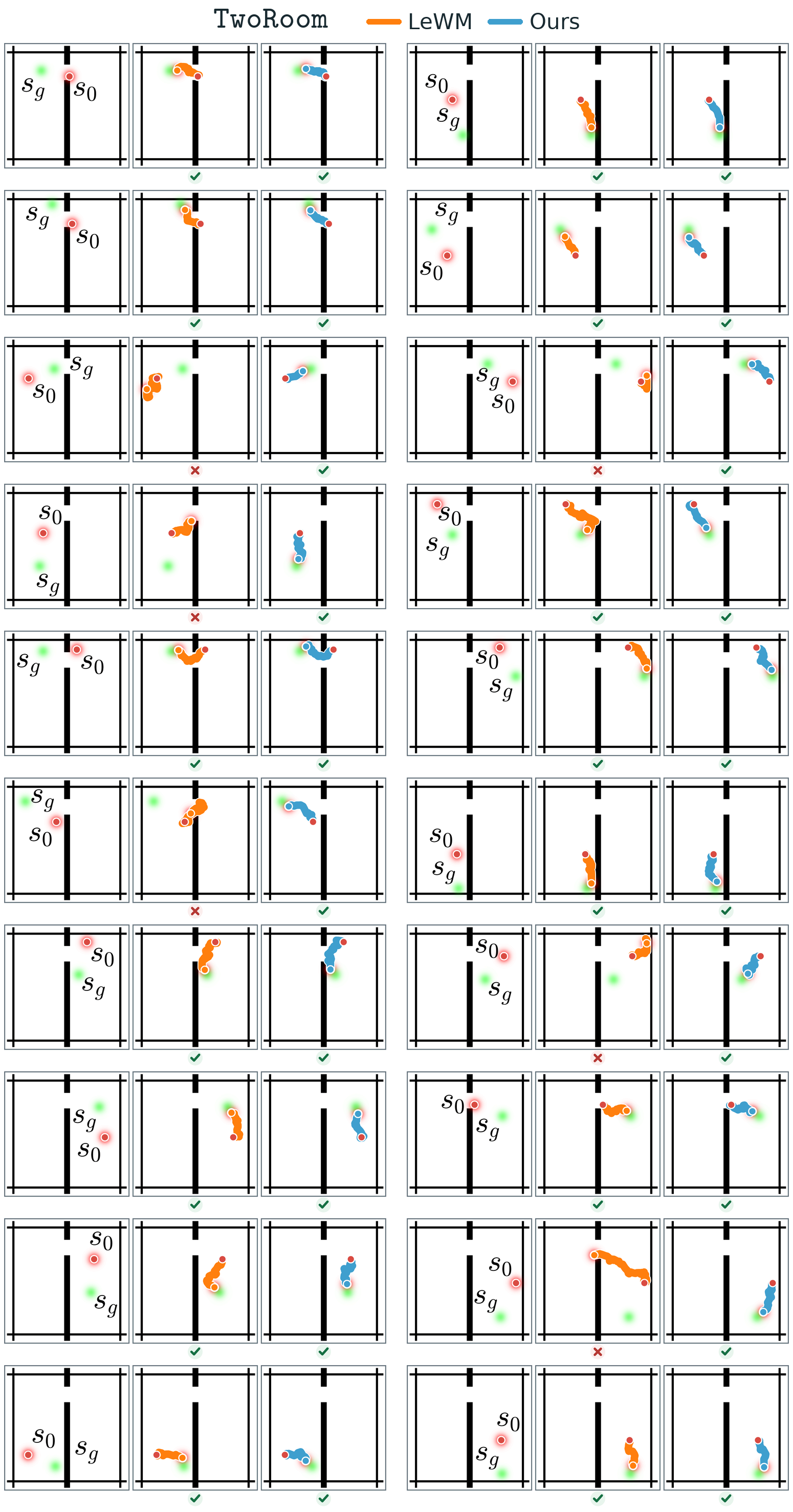}
    \caption{Exemplary rollouts of \Ours~against its base model.}
\end{figure}

\begin{figure}
    \centering
    \includegraphics[width=0.8\linewidth,height=0.91\textheight,keepaspectratio]{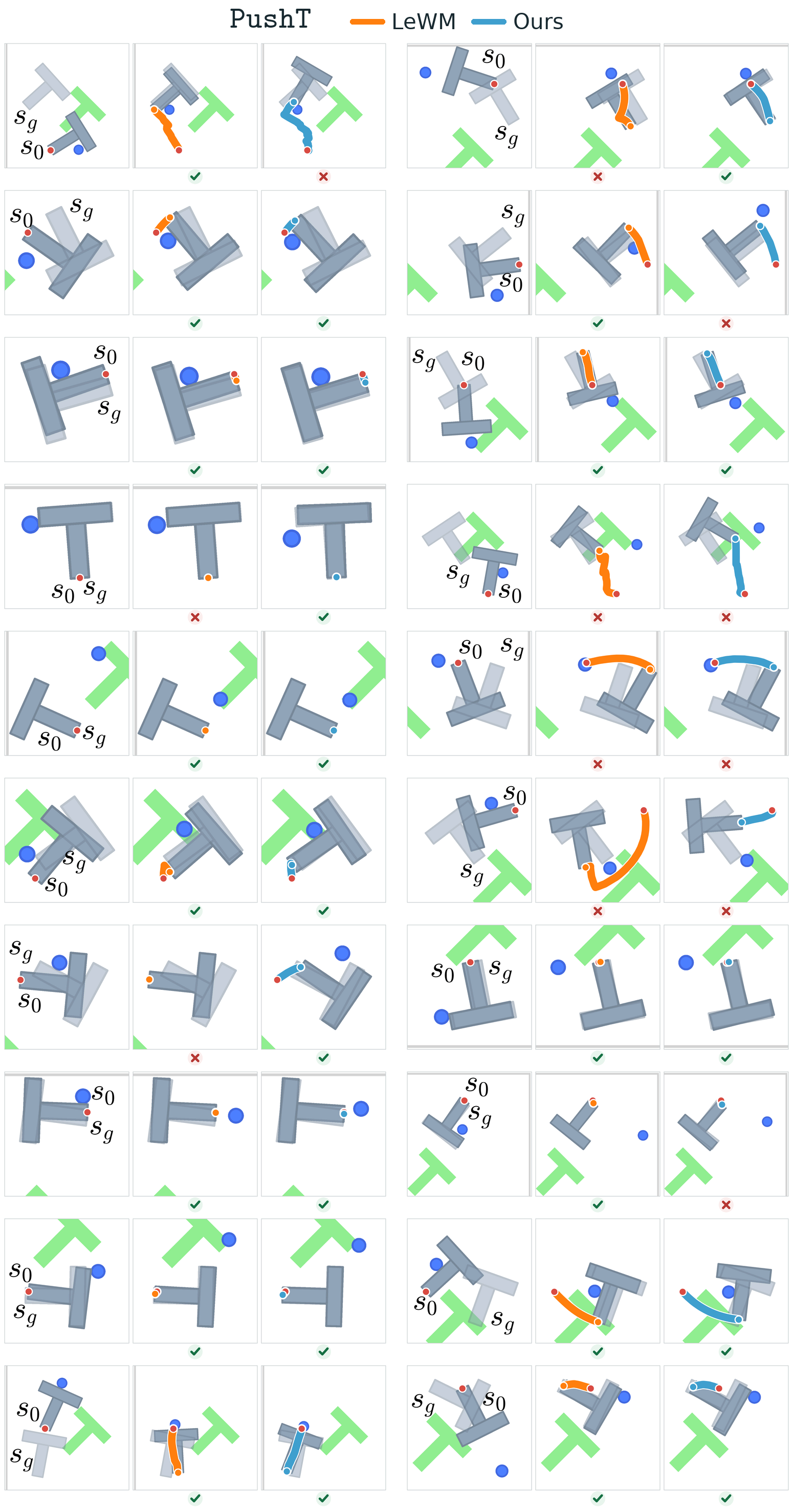}
    \caption{Exemplary rollouts of \Ours~against its base model.}
\end{figure}

\begin{figure}
    \centering
    \includegraphics[width=0.8\linewidth,height=0.91\textheight,keepaspectratio]{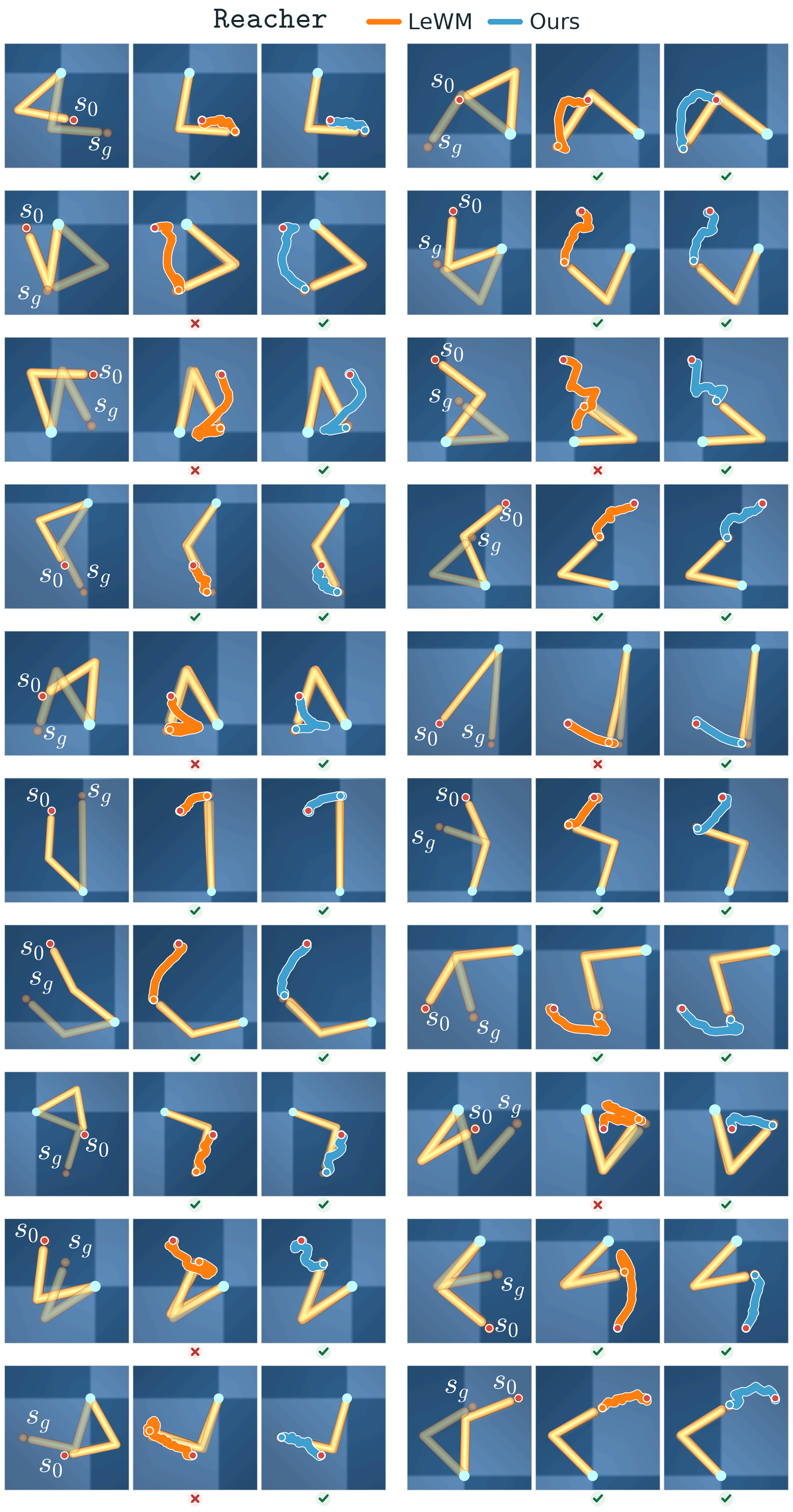}
    \caption{Exemplary rollouts of \Ours~against its base model.}
\end{figure}

\begin{figure}
    \centering
    \includegraphics[width=0.8\linewidth,height=0.91\textheight,keepaspectratio]{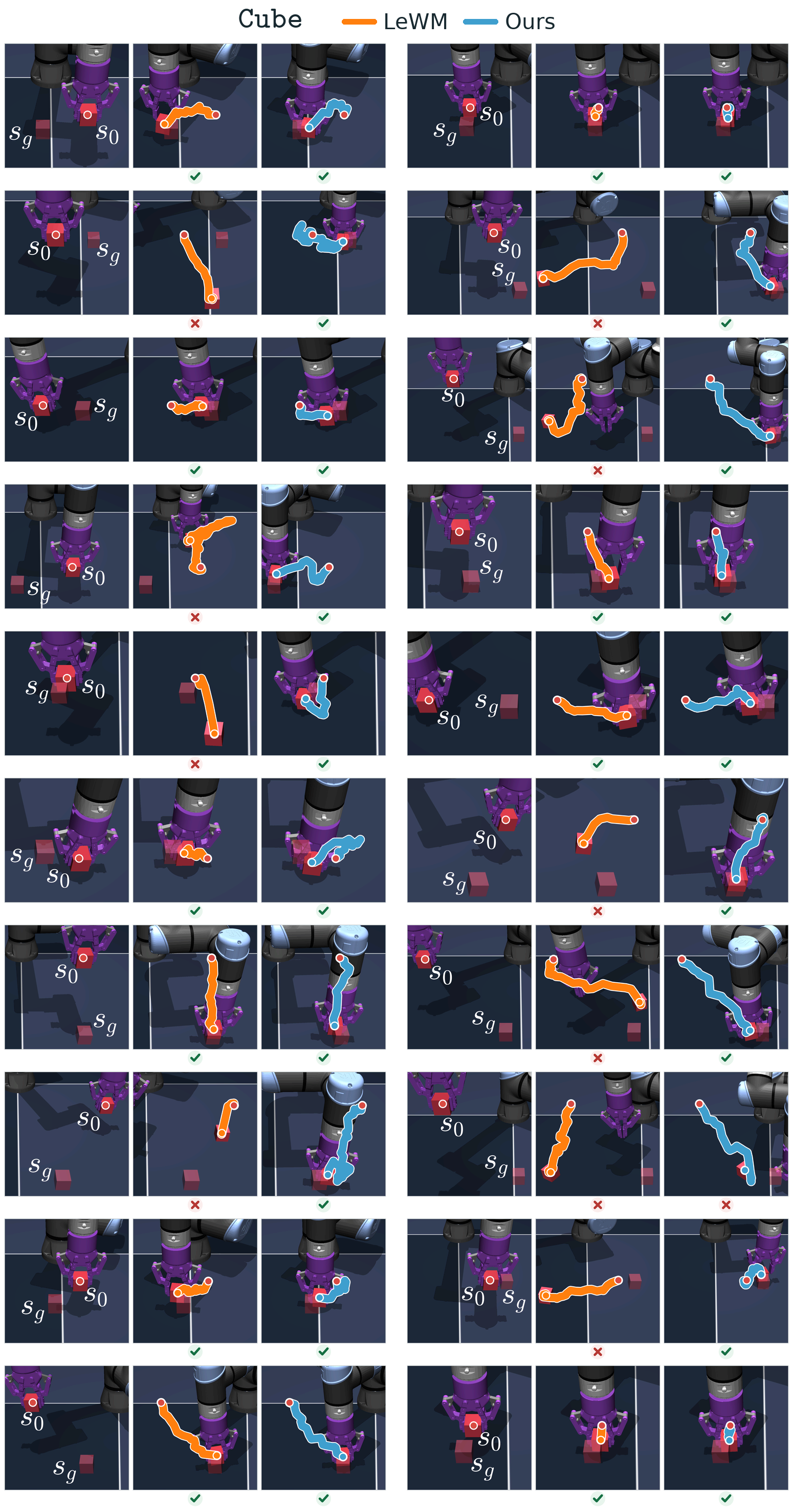}
    \caption{Exemplary rollouts of \Ours~against its base model.}
\end{figure}

%% file: tables/04_lewm_tasks_standard_plan.tex
\begin{table*}
  \centering
  \caption{\textbf{Success rate on the LeWM evaluation tasks under the \texttt{standard} budget.} We evaluate on the tasks released by \citet{maes2026leworldmodel} (50 per environment), planning with 300 candidates, 30 elites and 10 CEM iterations (30 in \envname{PushT}) over 50 controls. Entries report the mean success rate (\%) and its standard deviation across five planning seeds (43--47). Bold marks the best method in each environment, and asterisks mark checkpoints we reproduced.}
  \label{tab:lewm-tasks-standard-plan}
  \small
  \setlength{\tabcolsep}{7pt}
  \begin{tabular}{@{}lcccc@{}}
    \toprule
    \textbf{Method} & \envname{TwoRoom} & \envname{PushT} & \envname{Reacher} & \envname{Cube} \\
    \midrule
    \textbf{LeWM + \Ours} & $95.6 \pm 3.3$ & $91.2 \pm 2.3$ & $84.4 \pm 2.6$ & $65.6 \pm 1.7$ \\
    \midrule
    LeWM & $87.2 \pm 1.1$ & $93.6 \pm 1.7$ & $75.6 \pm 5.5$ & $73.6 \pm 2.6$ \\
    \rowcolor[gray]{0.95}
    Sub-JEPA & $93.6 \pm 0.9$ & \textbf{\boldmath $95.2 \pm 2.3$} & $76.4 \pm 3.3$ & $80.0 \pm 2.4$ \\
    SMWM & $92.0 \pm 2.4$ & $85.6 \pm 3.3$ & $64.4 \pm 3.0$ & $83.2 \pm 1.1$ \\
    \rowcolor[gray]{0.95}
    $\Sigma$-LeWM & $92.8 \pm 1.8$ & $94.0 \pm 1.4$ & $80.4 \pm 1.7$ & $83.6 \pm 2.6$ \\
    SALT & $96.0 \pm 0.0$ & $85.2 \pm 1.8$ & $73.2 \pm 5.4$ & \textbf{\boldmath $87.6 \pm 0.9$} \\
    \rowcolor[gray]{0.95}
    Fast-LeWM & $91.2 \pm 1.8$ & $92.0 \pm 2.4$ & $82.0 \pm 6.9$ & $78.4 \pm 2.6$ \\
    RC-aux & $94.0 \pm 0.0$ & $88.8 \pm 1.8$\textsuperscript{*} & $83.6 \pm 6.2$ & $71.6 \pm 1.7$ \\
    \rowcolor[gray]{0.95}
    NGC & \textbf{\boldmath $100.0 \pm 0.0$} & $94.4 \pm 2.2$ & \textbf{\boldmath $91.2 \pm 2.7$} & $80.8 \pm 3.6$ \\
    Random CEM & $22.0 \pm 2.0$ & $0.4 \pm 0.9$ & $9.6 \pm 5.5$ & $48.0 \pm 3.2$ \\
    \bottomrule
  \end{tabular}
\end{table*}

%% file: tables/05_lewm_tasks_low_plan.tex
\begin{table*}
  \centering
  \caption{\textbf{Success rate on the LeWM evaluation tasks under the \texttt{low} budget.} We evaluate on the tasks released by \citet{maes2026leworldmodel} (50 per environment), planning with 64 candidates, 8 elites and 3 CEM iterations over 25 controls. Entries report the mean success rate (\%) and its standard deviation across five planning seeds (43--47). Bold marks the best method in each environment, and asterisks mark checkpoints we reproduced.}
  \label{tab:lewm-tasks-low-planner}
  \small
  \setlength{\tabcolsep}{7pt}
  \begin{tabular}{@{}lcccc@{}}
    \toprule
    \textbf{Method} & \envname{TwoRoom} & \envname{PushT} & \envname{Reacher} & \envname{Cube} \\
    \midrule
    \textbf{LeWM + \Ours} & $76.4 \pm 2.2$ & $22.4 \pm 4.3$ & $29.2 \pm 4.1$ & $58.4 \pm 1.7$ \\
    \midrule
    LeWM & $68.0 \pm 5.1$ & $15.6 \pm 2.6$ & $34.0 \pm 6.8$ & $58.0 \pm 2.4$ \\
    \rowcolor[gray]{0.95}
    Sub-JEPA & $78.8 \pm 4.1$ & $19.6 \pm 3.8$ & $31.6 \pm 5.2$ & $56.4 \pm 2.2$ \\
    SMWM & $86.8 \pm 1.1$ & \textbf{\boldmath $34.8 \pm 3.3$} & $38.0 \pm 5.5$ & $59.2 \pm 3.9$ \\
    \rowcolor[gray]{0.95}
    $\Sigma$-LeWM & $76.0 \pm 2.0$ & $32.4 \pm 4.8$ & $35.6 \pm 4.6$ & $61.6 \pm 2.2$ \\
    SALT & $88.4 \pm 2.2$ & $33.2 \pm 8.6$ & $36.8 \pm 7.6$ & \textbf{\boldmath $64.4 \pm 3.0$} \\
    \rowcolor[gray]{0.95}
    Fast-LeWM & $76.4 \pm 3.0$ & $30.8 \pm 4.1$ & $35.2 \pm 8.2$ & $59.2 \pm 4.1$ \\
    RC-aux & $81.2 \pm 2.3$ & $16.8 \pm 1.8$\textsuperscript{*} & \textbf{\boldmath $41.2 \pm 5.0$} & $62.0 \pm 2.4$ \\
    \rowcolor[gray]{0.95}
    NGC & \textbf{\boldmath $97.6 \pm 1.7$} & $13.6 \pm 3.8$ & $34.4 \pm 5.9$ & $60.0 \pm 2.4$ \\
    Random CEM & $22.8 \pm 4.6$ & $0.0 \pm 0.0$ & $3.2 \pm 3.0$ & $46.4 \pm 2.6$ \\
    \bottomrule
  \end{tabular}
\end{table*}

%% file: tables/06_our_tasks_action_chunking.tex
\begin{table}[htbp]
\centering
\caption{Post-trained LeWM success (\%) with 5-action and 25-action chunks. Each entry gives the mean and sample standard deviation across planning seeds 43--47 on 1,000 held-out tasks per environment.}
\label{tab:action-chunking}
\small
\setlength{\tabcolsep}{4pt}
\begin{tabular}{@{}cccccc@{}}
\hline
\textbf{CEM planning budget} & \textbf{Chunk size \( c \)} & \envname{TwoRoom} & \envname{PushT} & \envname{Reacher} & \envname{Cube} \\ \hline
\texttt{low} & 5 & $79.2\pm1.2$ & $44.3\pm1.8$ & {$31.2\pm0.7$} & $66.4\pm0.4$ \\
\texttt{low} & 25 & $84.8\pm0.6$ & $47.4\pm0.6$ & $26.2\pm1.2$ & $56.7\pm1.0$ \\
\texttt{standard} & 5 & $98.8\pm0.4$ & $65.3\pm0.5$ & $94.1\pm0.6$ & $93.3\pm0.7$ \\
\texttt{standard} & 25 & $99.4\pm0.2$ & $48.3\pm0.4$ & $57.5\pm0.7$ & $83.5\pm1.0$ \\
\hline
\end{tabular}
\end{table}